\PassOptionsToPackage{table}{xcolor}
\documentclass[10pt,letterpaper]{applemlr}
\usepackage{amsmath,amssymb,amsthm,mathtools,xspace,enumitem,url}
\usepackage{longtable,array,tabularx,alltt,float,needspace,wrapfig}
\usepackage{fix-cm}
\usepackage{pifont}
\usepackage{adjustbox}
\usepackage{colortbl}
\usepackage{algorithm,algpseudocode}
\usepackage{tikz}
\usetikzlibrary{arrows.meta,positioning}

\newcolumntype{Y}{>{\raggedright\arraybackslash}X}
\newcolumntype{R}{>{\raggedleft\arraybackslash}X}
\definecolor{kblue}{HTML}{18686E}
\definecolor{korange}{HTML}{C23230}
\definecolor{kpale}{HTML}{EDF5F5}
\definecolor{titlegray}{HTML}{F2F2F2}
\definecolor{titleink}{HTML}{103038}
\definecolor{brandprimary}{HTML}{C23230}
\definecolor{brandsecondary}{HTML}{18686E}
\definecolor{cmarkgreen}{HTML}{1E8E3E}
\definecolor{xmarkred}{HTML}{C23230}
\colorlet{acc}{kblue}
\colorlet{acc2}{korange}

\hypersetup{
  colorlinks=true,
  linkcolor=kblue,
  citecolor=kblue,
  urlcolor=kblue,
  pdftitle={PIVOT: Reference-Calibrated Progress from Vision-Language-Action Representations},
  pdfauthor={Anda He; Haojian Huang}
}

\newcommand{\method}{PIVOT\xspace}

\newcommand{\realresult}[1]{#1}

\newtheorem{proposition}{Proposition}

\makeatletter
\DeclareRobustCommand\onedot{\futurelet\@let@token\@onedot}
\def\@onedot{\ifx\@let@token.\else.\null\fi\xspace}

\makeatother

\titlespacing*{\section}{0pt}{2.0ex plus .4ex minus .2ex}{0.80ex}
\titlespacing*{\subsection}{0pt}{1.5ex plus .3ex minus .2ex}{0.60ex}
\titlespacing*{\subsubsection}{0pt}{1.25ex plus .3ex minus .2ex}{0.50ex}
\titlespacing*{\paragraph}{0pt}{0.85ex plus .25ex minus .15ex}{0.55em}

\AtBeginDocument{%
  \setlength{\abovedisplayskip}{6pt plus 2pt minus 2pt}%
  \setlength{\belowdisplayskip}{6pt plus 2pt minus 2pt}%
}
\setlist{itemsep=1.6pt, topsep=2.5pt, parsep=0pt, leftmargin=*}

\allowdisplaybreaks[1]


\newlength{\colw}
\AtBeginDocument{\setlength{\colw}{0.86\textwidth}}

\newcommand{\urlproject}{https://anda-he.github.io/PIVOT-Web/}
\newcommand{\urlcode}{https://github.com/Anda-he/PIVOT-CodeBase}
\newcommand{\projectlinks}{%
  \href{\urlproject}{\raisebox{-0.22em}{\includegraphics[height=1.14em]{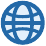}}\hspace{0.32em}\sffamily\fontseries{b}\selectfont Project Page}\hspace{1.45em}%
  \href{\urlcode}{\raisebox{-0.22em}{\includegraphics[height=1.14em]{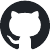}}\hspace{0.34em}\sffamily\fontseries{b}\selectfont Code}}

\DeclareRobustCommand{\projectleadmark}{%
  \raisebox{0.04em}{\begin{tikzpicture}[x=0.82em,y=0.82em,baseline=0pt]
    \fill[brandprimary] (0,0) -- (0,0.52) -- (0.28,0.28) -- (0.50,0.64) -- (0.72,0.28) -- (1.00,0.52) -- (1.00,0) -- cycle;
  \end{tikzpicture}}}

\renewcommand\authorformat[2][]{\mbox{\sffamily\fontseries{b}\selectfont #2\textsuperscript{#1}}}

\renewcommand{\mymaketitle}{%
  \begin{tcolorbox}[enhanced,frame hidden,colback=titlegray,arc=12pt,
    left=12pt,right=12pt,top=7.5pt,bottom=7.5pt,before skip=0pt,after skip=4.5pt]
    \setlength{\parindent}{0pt}\setlength{\parskip}{0pt}
    \begin{minipage}[c]{0.79\linewidth}
      \raggedright\fontfamily{comfortaa}\fontseries{b}\fontsize{15.8}{20.4}\selectfont\color{titleink}%
      \IfFileExists{figures/wordmark.png}{%
        \raisebox{-0.03em}{\includegraphics[height=0.80em]{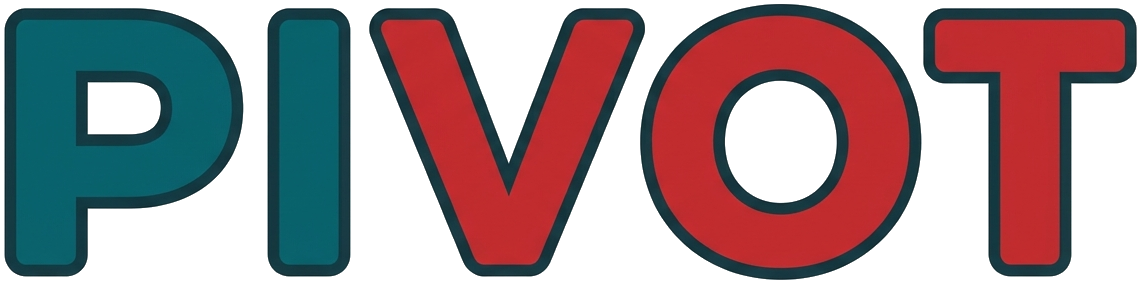}}%
        \hspace{0.09em}\textcolor{brandprimary}{\flatroundbox[1.02][0.90]{:}}\hspace{0.22em}%
        \flatroundwrap[1.01][0.90]{Reference-Calibrated Progress from Vision--Language--Action Representations}%
      }{%
        \flatroundwrap[1.01][0.90]{PIVOT: Reference-Calibrated Progress from Vision--Language--Action Representations}%
      }%
    \end{minipage}\hfill
    \begin{minipage}[c]{0.185\linewidth}
      \centering
      \includegraphics[width=\linewidth]{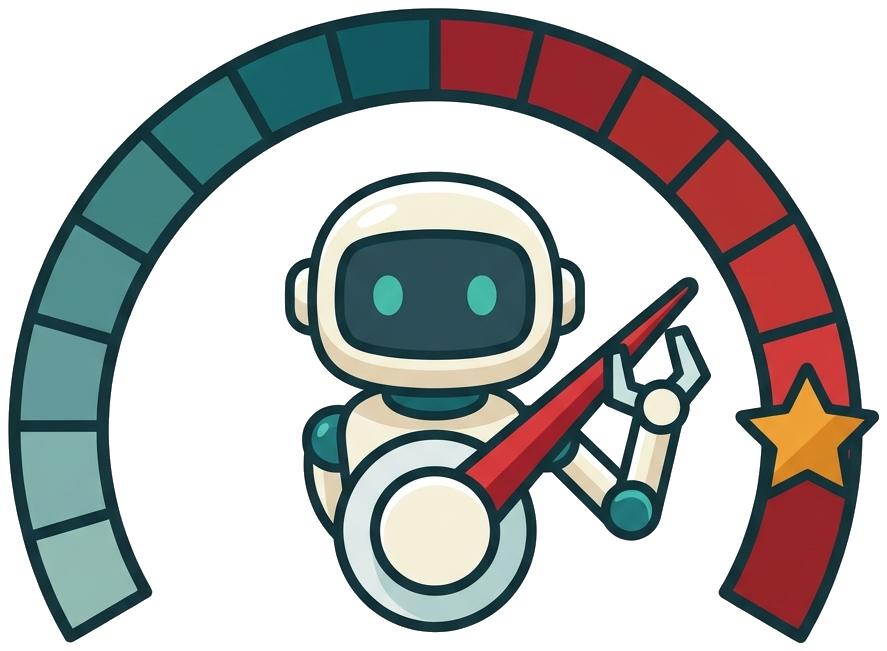}
    \end{minipage}\par\vspace{4.5pt}
    {\raggedright\fontsize{10}{12.4}\selectfont\authorlist\par}
    \vspace{3pt}
    {\raggedright\sffamily\color{fgcolor}\fontsize{7.85}{10.2}\selectfont
      \mbox{\textsuperscript{1}University of Wisconsin--Madison}\quad
      \mbox{\textsuperscript{2}The University of Hong Kong}\quad
      \mbox{\textsuperscript{3}The Hong Kong University of Science and Technology (GZ)}\par
      \vspace{1.8pt}
      \textsuperscript{\textdagger}Corresponding author\qquad
      \textsuperscript{\projectleadmark}Project lead\par}
    \vspace{3.5pt}
    {\sffamily\fontsize{9.2}{11.2}\selectfont\projectlinks\hfill{\color{fgcolor!75}December 2026}\par}
    \vspace{4pt}
    {\fontsize{8.95}{10.8}\selectfont\abstractlist\par}
  \end{tcolorbox}
  \FloatBarrier
}

\author[1]{Anda He}
\author[2,3,\textdagger,\projectleadmark]{Haojian Huang}

\abstract{Fine-grained task-progress estimation is central to process reward modeling for robot manipulation: feedback must recognize milestones such as securing a grasp and distinguish continued holding from an object slipping. Existing progress estimators often track the broad temporal arc of an execution yet struggle to separate visually similar states with markedly different task progress. We introduce \method{}, which constructs fine-grained progress feedback from frozen vision--language--action (VLA) representations using a single successful demonstration. Its core mechanism combines the task stage inferred from these representations with their overall strength of agreement with the reference trajectory. The demonstration provides both the progress coordinate and the calibration targets, combining both signals into a single progress function without training a separate reward model. Evaluated on local manipulation state gains in official LIBERO demonstrations and trajectory-level temporal ordering on real-robot Open X-Embodiment demonstrations, \method{} tracks execution order closely and identifies local progress gains more accurately than compared estimators. The same feedback improves task success when selecting among short action previews and supplies effective weights for offline reward-weighted behavior cloning.
}

\begin{document}
\maketitle
\vspace{2pt}
\begin{minipage}{\textwidth}
\centering
\captionsetup{hypcap=false}
\includegraphics[width=\linewidth]{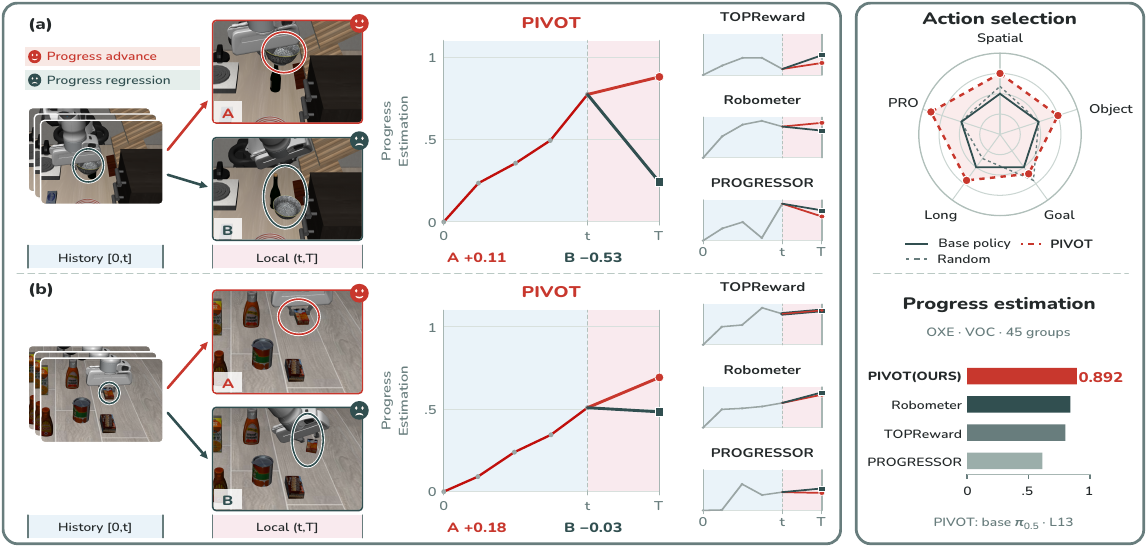}
\captionof{figure}{\textbf{Fine-grained progress feedback for robot control.}
Panels (a) and (b) compare \method{} against three baselines on manipulation segments where a shared history branches at step $t$ into a local advance $A$ (crimson) and a regression $B$ (slate-teal). Each estimator uses a single normalization across both examples; endpoint annotations report changes from $t$, and horizontal widths denote phases. Upper right: LIBERO and LIBERO-PRO action-selection gains over the base policy. Lower right: trajectory-level temporal correlation ($\operatorname{VOC}_0$) on real-robot Open X-Embodiment trajectories.}
\label{fig:banner}
\end{minipage}
\par\vspace{4pt}

\section{Introduction}
\label{sec:introduction}
A robot must distinguish a secured grasp from a missed one and, after lifting, recognize whether the object remains held or has slipped. Fine-grained progress feedback must reflect whether these task-relevant states are achieved, maintained, or lost~\citep{zhang2026progresssurvey} (Figure~\ref{fig:banner}). Collecting failure trajectories or dense subtask labels for every new task is expensive, whereas a single successful demonstration is easy to obtain and directly records the ordered states of a valid execution. Demonstrations already support video-conditioned policies, hierarchical execution, and in-context sub-goal prompting~\citep{jain2024vid2robot,xu2018ntp,patel2026behaviorprompting,huang2026roboticl}. For progress evaluation, intermediate demonstrated states carry rich task structure beyond a terminal goal image, though relating them to new observations requires robustness to differences in appearance, motion, and execution speed.

\begin{wrapfigure}{r}{0.49\textwidth}
\vspace{-10pt}
\centering
\includegraphics[width=\linewidth]{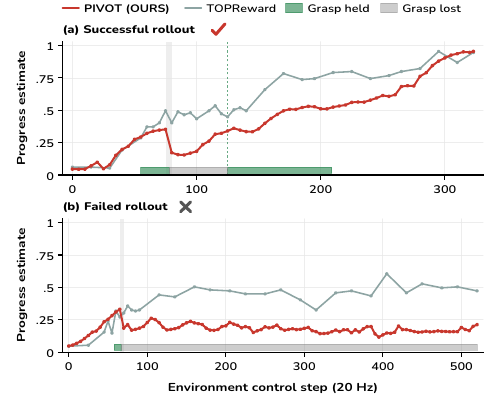}
\caption{\textbf{Fine-grained progress during manipulation.}
Two LIBERO rollouts ending in success (a) and failure (b). Phase strips bridge brief contact gaps; each estimator uses one affine display scale across both rollouts.}
\label{fig:task06_progress}
\vspace{-8pt}
\end{wrapfigure}

Video-based estimators learn temporal correspondences and progress representations from ordered frames~\citep{dwibedi2019tcc,zakka2021xirl}, and PROGRESSOR learns goal-conditioned progress from relative timing~\citep{ayalew2025progressor}. Yet a score can follow the broad course of an execution while barely responding when an object slips, because two outcomes near the same reference position may differ in whether a grasp is secured or contact is retained. Recent work addresses this limitation through subtask-supervised relative progress~\citep{tan2026general}, local event relations~\citep{nie2026event2reward}, and value models designed to avoid temporal shortcuts that overlook failures and regressions~\citep{huang2026rynnvalue}. Together, these studies highlight the need to capture local manipulation states alongside trajectory-level ordering~\citep{zhai2025vlac,zhang2025rewind} (Figure~\ref{fig:task06_progress}).

Vision--language--action (VLA) representations provide a natural lens for this problem. Models such as OpenVLA and $\pi_{0.5}$ map visual observations and language instructions directly to robot actions~\citep{kim2024openvla,physicalintelligence2025pi05}, making gripper--object geometry, contact alignment, and task structure directly informative in their internal features. Supervised probes can recover outcome signals from frozen VLA features~\citep{zhang2026frozenvla}, and mechanistic analyses reveal interpretable manipulation features whose roles vary across backbone depth~\citep{swann2026sparse,grant2026features}. We ask whether the ordered states of a single successful demonstration suffice to extract accurate, fine-grained progress feedback from these frozen representations without training any outcome-supervised reward model or probe.

We introduce \method{}, which turns frozen VLA features into a task-specific progress function calibrated solely from one successful demonstration (Figure~\ref{fig:method}). Matching an observation against the full reference sequence yields a smooth estimate of its task stage. However, normalized similarity weights capture only relative agreement among reference frames and discard changes in overall matching strength; two observations can receive nearly identical stage estimates even when one departs sharply from successful execution. \method{} retains both signals: the inferred reference phase locates where an observation falls along the demonstration, while the calibrated log matching strength measures how closely it still aligns with successful execution. Held-out reference frames both anchor the progress coordinate and calibrate the balance between these two terms via convex anchor-level CRPS minimization. Our main contributions are:
\begin{itemize}
  \item \textbf{Progress from frozen VLA representations.} Frozen VLA features yield stronger ordering from one reference than SigLIP and DINOv2 under a common estimator, peaking at middle layers.
  \item \textbf{Reference-calibrated progress feedback.} We combine reference phase with calibrated matching strength via leave-out calibration, resolving local manipulation outcomes without reward training.
  \item \textbf{Evaluation across ordering and control.} We validate \method{} on real-robot ordering (Open X-Embodiment), local gains (LIBERO), closed-loop selection (LIBERO, LIBERO-PRO), and offline weighted BC.
\end{itemize}

\section{Related Work}
\label{sec:related_work}
\begin{figure}[tb]
\centering
\includegraphics[width=\linewidth]{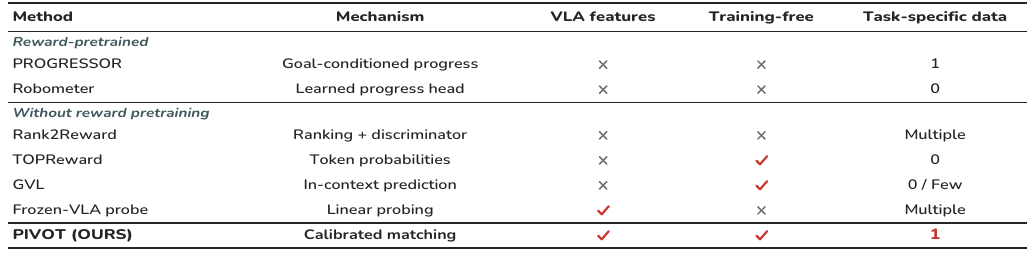}
\caption{\textbf{Comparison of progress evaluator requirements.}
Representative configurations~\citep{yang2024rank2reward,ayalew2025progressor,chen2026topreward,liang2026robometer,ma2025gvl,zhang2026frozenvla}. Training-free excludes reward-specific model training (including pretraining and probes) while permitting scalar calibration. Data counts exclude query inputs and instructions; PROGRESSOR uses one goal image, \method{} uses one successful demonstration, and GVL supports zero-shot or same-task few-shot configurations.}
\label{fig:method_comparison}
\end{figure}

\paragraph{Representations for robot manipulation.}
R3M, MVP, and Voltron supply reusable visual features for manipulation through temporal structure, masked reconstruction, and language grounding~\citep{nair2023r3m,radosavovic2023mvp,karamcheti2023voltron}, while VC-1 benchmarks visual transfer across embodied domains~\citep{majumdar2023vc1}. RT-1 and RT-2 connect vision and language directly to robot control~\citep{brohan2023rt1,zitkovich2023rt2}, and Octo, OpenVLA, and the $\pi_0$ family extend generalist policies across tasks and embodiments~\citep{octo2024,kim2024openvla,black2025pi0,physicalintelligence2025pi05}. Backbone insulation and representation regularization further examine how to preserve pretrained knowledge while aligning features with robot states~\citep{driess2025insulation,kim2026contrastive}. Mechanistic analyses study manipulation-relevant features across layers~\citep{swann2026sparse,grant2026features}, and outcome-supervised probes recover value-like signals from frozen VLA features using successful and failed trajectories to rank simulator-backed action proposals without policy updates~\citep{zhang2026frozenvla}. Related studies also investigate reliable multi-view neighborhood dynamics, multimodal perception under physical visual stress, and perception-augmented robot agents~\citep{tuned,macsurvey,robostressbench,roboharnessk1}.

\paragraph{Visual progress and reward learning.}
Progress reward models vary in supervision, inference inputs, and output signals~\citep{zhang2026progresssurvey}. Temporal and cross-view correspondence methods align observations across executions~\citep{sermanet2018tcn,dwibedi2019tcc,zakka2021xirl}, while goal-conditioned representations provide image- or language-based feedback~\citep{ma2023vip,ma2023liv}. Human segment preferences supervise rewards and task-aligned representations~\citep{christiano2017preferences,tian2024rapl}, and Rank2Reward pairs temporal frame ranking with a learned correction for policy--demonstration distribution shift~\citep{yang2024rank2reward}. PROGRESSOR learns goal-conditioned progress from video timing, TOPReward extracts zero-shot rewards from pretrained video--language token probabilities, and Robometer trains a progress head from trajectory comparisons~\citep{ayalew2025progressor,chen2026topreward,liang2026robometer}. Instruction-tuned models predict progress reasoning or rollout completion~\citep{zhang2026progresslm,lee2026roboreward}, while RynnValue estimates temporal distance while countering sequence-position and previous-value shortcuts~\citep{huang2026rynnvalue}. Process-level methods track state transitions within executions~\citep{zhai2025vlac,zhang2025rewind}: Robo-Dopamine supervises relative multi-view progress using subtask annotations, and Event2Reward incorporates event relations for stalls, regressions, and recoveries~\citep{tan2026general,nie2026event2reward}. For control, V-GPS reranks sampled actions with offline-learned action values, RoVer scores and refines candidate actions, and RoboMonkey pairs action sampling with learned verification~\citep{nakamoto2025vgps,dai2025rover,kwok2025robomonkey}. More broadly, agentic manipulation frameworks combine verification-gated skill orchestration, counterfactual outcome learning, and world-action rehearsal~\citep{affordanceharness,roboaware,worldactionagent,racap}, while recent benchmarks evaluate video context repair, dynamic spatial reasoning, stateful long-horizon execution, and structured dependency understanding~\citep{ffr,evoempirbench,worldlines,embodiedagentarena,puzzlemixescape2026,dependeval,skillsbench2026}.

\paragraph{Demonstrations as task context.}
Demonstrations supply deployment-time task context for policy conditioning, transfer, and evaluation~\citep{huang2026roboticl}. One-shot imitation and multimodal prompting condition policies on task examples~\citep{duan2017oneshot,jiang2023vima}; video-conditioned and in-context policies predict actions from demonstrated robot or human videos, as in Vid2Robot, ICRT, JEV-WAM, and I-WAM~\citep{jain2024vid2robot,fu2025icrt,jevwam2026,iwam2026}. RICL fine-tunes a VLA on retrieved observation--action pairs, whereas BPP uses sensorimotor demonstrations for dense sub-goal guidance~\citep{sridhar2025ricl,patel2026behaviorprompting}. Geometric transfer aligns demonstrated object relations~\citep{dipalo2024dinobot,simeonov2023rndf}, and world in-context learning refines task memory via simulator rehearsal~\citep{fang2026wicl}. Demonstrations also condition evaluators: RoboCLIP yields episode-level rewards, while GVL scores shuffled frames from labeled examples~\citep{sontakke2023roboclip,ma2025gvl}. \method{} uses one successful reference for both ordered features and calibration targets, combining phase with calibrated matching strength (Figure~\ref{fig:method_comparison}).

\section{Method}
\label{sec:method}
\begin{figure}[tb]
\centering
\includegraphics[width=\linewidth]{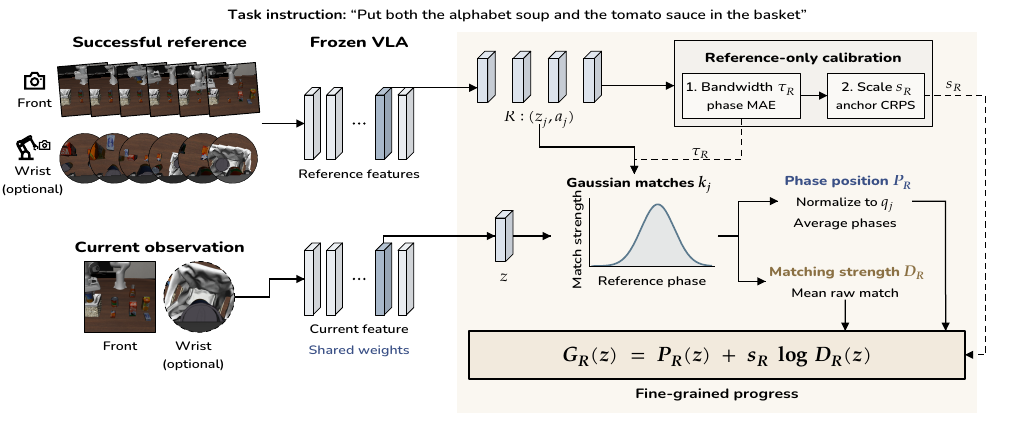}
\caption{\textbf{\method{} estimates progress from a calibrated reference profile.}
A shared frozen VLA encodes both the successful reference demonstration and the current observation, pairing reference features with normalized phases. Gaussian matching across the full reference yields a phase position and a matching strength. Reference-only leave-out phase prediction selects the bandwidth, and anchor-level CRPS calibrates how both terms combine into a global progress score. Solid arrows trace forward computation; dashed arrows supply calibrated parameters. Representative frames are shown with a schematic matching profile; reference and query share identical views.}
\label{fig:method}
\end{figure}

Two observations can both resemble pre-insertion even when the peg is aligned with the hole in one and displaced onto the rim in the other. Useful progress feedback must separate insertion readiness from states requiring adjustment. \method{} compares frozen robot-trained VLA features against one successful demonstration, estimating the reference phase while preserving overall matching strength (Figure~\ref{fig:method}). Below, we extract multi-view instruction-conditioned features and define the reference phase coordinate (Section~3.1), derive both phase position and log matching strength from Gaussian kernel matching (Section~3.2), calibrate their relative scale using only held-out reference states via convex CRPS minimization (Section~3.3), and form a unified scalar progress score for downstream control (Section~3.4).

\subsection{VLA features and a reference coordinate}
Gripper--object geometry, contact, and alignment directly inform action prediction, making robot-trained representations well suited for progress evaluation. Mechanistic studies of VLA models likewise observe depth-dependent goal structure and interpretable manipulation features~\citep{grant2026features,swann2026sparse}.

Let $z=f_\theta(o,\ell)\in\mathbb{R}^d$ denote the unit-normalized feature vector for observation $o$ and task instruction $\ell$. In $\pi_{0.5}$, synchronized front and wrist images share a single backbone pass with $\ell$. We extract the selected layer's last valid instruction-token representation, average-pool each view's spatial tokens onto a $4\times 4$ grid, flatten each grid, unit-normalize all three groups separately, and unit-normalize their equal-weight concatenation (Appendix~\ref{sec:supp_features}). Separate normalization balances global scene layout, close-range wrist geometry, and language context so that no single token group dominates cosine similarity.

For the $n$ sampled observations of the reference demonstration, we define
\begin{equation}
 R=\{(z_j,u_j)\}_{j=1}^{n},\qquad
 a_j=\frac{u_j-u_1}{u_n-u_1},
 \label{eq:reference-phase}
\end{equation}
where $u_j$ is the original frame or control-step index with $u_n>u_1$. The reference \emph{phase} $a_j\in[0,1]$ records the normalized temporal position of state $j$ along the successful demonstration.

\subsection{Phase position and reference agreement}
Because a query observation can resemble multiple reference states, we assign smooth positive weights via Gaussian matching:
\begin{equation}
 k_j(z)=\exp\!\left[-\frac{\|z-z_j\|_2^2}{2\tau_R}\right],\qquad
 q_j(z)=\frac{k_j(z)}{\sum_k k_k(z)}.
 \label{eq:reference-kernel}
\end{equation}
For unit vectors, $k_j(z)=\exp[(z^\top z_j-1)/\tau_R]$ maps cosine similarity monotonically to positive match values, with bandwidth $\tau_R>0$ controlling kernel sharpness. Taking the weighted average of reference phases gives the kernel-regression estimate~\citep{nadaraya1964regression}:
\begin{equation}
 P_R(z)=\sum_j q_j(z)a_j.
 \label{eq:phase-position}
\end{equation}

Normalized weights $q_j(z)$ reflect only relative similarity across reference states. Scaling all $k_j(z)$ by a common positive factor leaves $q_j(z)$ and $P_R(z)$ unchanged, even when agreement weakens uniformly across the entire reference. For example, if an object slips mid-reach, every kernel match $k_j(z)$ drops together while their ratios $q_j(z)$ can remain nearly constant, masking the setback inside $P_R(z)$. We capture overall reference agreement via the mean match and its logarithm:
\begin{equation}
 D_R(z)=\frac{1}{n}\sum_j k_j(z),\qquad C_R(z)=\log D_R(z).
 \label{eq:reference-support}
\end{equation}
Averaging across reference nodes makes $D_R$ invariant to reference length, and taking the logarithm converts any common scaling factor $c>0$ into an additive shift $\log c$, which calibration maps onto the phase scale.

\subsection{Reference-only calibration}
We calibrate the weight of matching strength using only the known reference phases by holding out each reference node and predicting its phase from the remaining nodes. First, we select the bandwidth $\tau_R$ by minimizing held-out phase MAE. For each held-out center $i$, the admissible anchor set $\mathcal{B}_i$ excludes node $i$, any duplicate source or feature nodes, and their immediate sampled neighbors to prevent trivial self-matches (Appendix~\ref{sec:supp_ref_construction}). Holding out each state against non-adjacent anchors naturally exposes varying levels of representation mismatch along the demonstration, providing the calibration signal without requiring any failure rollouts.

Matching center $i$ against anchors $j\in\mathcal{B}_i$ yields normalized weights $q_{ij}$ and log matching strength $C_i$. Because opposite-sign errors from earlier and later anchors can cancel inside the weighted mean $P_i$, we evaluate each anchor's prediction before averaging losses. We model each anchor prediction using a shared-scale logistic distribution for $s>0$:
\begin{equation}
 Y_{ij}\sim\operatorname{Logistic}(a_j+sC_i+d,s),
 \label{eq:anchor-prediction}
\end{equation}
where $d$ absorbs a common offset. Using a single phase-valued scale $s$ for both predictive spread and the conversion from dimensionless log matching strength to phase lets reference prediction errors determine both simultaneously without introducing an extra fusion weight. Restricting $s\geq 0$ ensures that weaker reference agreement cannot inflate the predicted progress of any anchor.

\begin{samepage}
We fit $s$ and $d$ with the continuous ranked probability score (CRPS), a strictly proper scoring rule that jointly evaluates location and dispersion~\citep{gneiting2007proper,jordan2019scoringrules}. For a logistic predictive distribution with $s>0$, CRPS admits the smooth closed form
\begin{gather}
 \operatorname{CRPS}(\operatorname{Logistic}(m,s),a)
 =s\,\phi\!\left(\frac{m-a}{s}\right),\\
 \phi(v)=2\log\cosh(v/2)+2\log 2-1.
 \label{eq:logistic-crps}
\end{gather}
\end{samepage}
Letting $\mathcal{I}=\{i:\mathcal{B}_i\ne\varnothing\}$, we minimize the expected anchor-level CRPS over the reference:
\begin{equation}
 (s_R,d_R)\in\operatorname*{arg\,min}_{s\geq 0,\,d}
 \frac{1}{|\mathcal{I}|}\sum_{i\in\mathcal{I}}\sum_{j\in\mathcal{B}_i}
 q_{ij}\,s\,\phi\!\left(\frac{a_j-a_i+d+sC_i}{s}\right).
 \label{eq:anchor-crps-fit}
\end{equation}
All valid centers contribute equally while anchors are weighted by $q_{ij}$, retaining both their phase spread and displacement during calibration. At the selected bandwidth, the objective in Eq.~\eqref{eq:anchor-crps-fit} is jointly convex in $(s,d)$ (Appendix~\ref{sec:supp_theory} and Appendix~\ref{sec:supp_numbers}).

\subsection{Global progress estimation}
After calibration, anchor $j$ predicts location $a_j+s_R C_R(z)+d_R$ for query feature $z$. Averaging across anchors yields $\sum_j q_j(z)[a_j+s_R C_R(z)+d_R]=P_R(z)+s_R C_R(z)+d_R$. Dropping the constant offset $d_R$ preserves all score differences and rankings, giving the \method{} progress score:
\begin{equation}
 \boxed{G_R(z)=P_R(z)+s_R\log D_R(z).}
 \label{eq:progress-score}
\end{equation}
Because $(\tau_R,s_R)$ are solved once per reference demonstration, evaluating a new observation requires only a single frozen backbone pass and inner products against the $n$ stored reference vectors.

\paragraph{From reference matching to progress feedback.}
Reference order anchors the meaning of phase, while frozen VLA features resolve fine manipulation geometry. Between two observations, $\Delta G_R=\Delta P_R+s_R\Delta\log D_R$: advancing phase raises the score at fixed agreement, whereas weaker agreement lowers the score at fixed phase whenever $s_R>0$. When phase advances while matching weakens, both terms jointly govern the net change. In the peg-insertion example, a rim-displaced pose incurs a stronger negative adjustment when its VLA representation agrees less closely with the successful demonstration and $s_R>0$, combining global stage estimation with sensitivity to local execution quality.

\paragraph{Progress rewards and downstream use.}
Progress increments define segment rewards $r(o_t,o_{t+h})=G_R(o_{t+h})-G_R(o_t)$, writing $G_R(o)$ for the score evaluated on $f_\theta(o,\ell)$. In closed-loop action selection, candidate rollouts from a shared starting state are ranked by this increment (equivalently by endpoint progress). For offline reward-weighted behavior cloning, progress feedback determines positive imitation weights following GVL~\citep{ma2025gvl}, as detailed in Section~\ref{sec:experiments}.

\section{Experiments}
\label{sec:experiments}
We evaluate whether frozen VLA representations can supply fine-grained progress feedback from a single successful demonstration across Open X-Embodiment (OXE), LIBERO, and LIBERO-PRO. Our experiments progress from passive trajectory evaluation to active downstream control, testing five aspects of \method{}: trajectory-level progress ordering across encoders and backbone depths, local recognition of manipulation state gains, closed-loop action selection, offline reward-weighted behavior cloning, and sensitivity to reference choice and calibration components. We study frozen $\pi_0$~\citep{black2025pi0}, $\pi_{0.5}$, and OpenVLA representations throughout.

\subsection{Progress Estimation}
We first evaluate whether predicted progress tracks execution order on real-robot demonstrations, comparing full progress estimators and then varying encoder family and layer depth under the same \method{} readout.

\paragraph{Data and models.}
Our OXE benchmark~\citep{oxe2023} spans 45 task--domain groups and 360 query trajectories with synchronized scene and wrist views. Each group provides one successful reference trajectory disjoint from the queries. We use base $\pi_0$ and $\pi_{0.5}$ at layer 13 and OpenVLA at layer 15, sampling 24 uniformly spaced observations per reference and query trajectory.

\paragraph{Baselines.}
We compare against three progress estimators using their native encoders and inputs (Appendix~\ref{sec:supp_baseline_inputs}): PROGRESSOR, which predicts goal-conditioned progress using the final reference frame as its goal with its EPIC-KITCHENS-pretrained checkpoint and no task-specific refinement~\citep{ayalew2025progressor}; TOPReward, which estimates completion via pretrained video--language token probabilities~\citep{chen2026topreward}; and Robometer, which predicts progress with a learned reward head~\citep{liang2026robometer}.

\paragraph{Metrics.}
Following value-order correlation~\citep{ma2025gvl}, $\operatorname{VOC}_0$ measures the Spearman correlation between predicted progress and chronological order. For scores $g=(g_1,\ldots,g_T)$ and time indices $\mathbf{t}=(1,\ldots,T)$,
\begin{equation}
 \operatorname{VOC}_0(g)=
 \begin{cases}
 \operatorname{Corr}(\operatorname{rank}(g),\mathbf{t}),
   &\operatorname{Var}(g)>0,\\
 0,&\text{otherwise},
 \end{cases}
 \label{eq:voc-definition}
\end{equation}
where $\operatorname{Corr}$ is Pearson correlation and tied scores receive average ranks. Kendall's $\tau_b$ handles ties analogously with the same zero-variance rule. We average trajectory scores within each task--domain group and weight all 45 groups equally.

\begin{table}[t]
\centering
\begin{minipage}[t]{0.388\linewidth}
\vspace{0pt}
\centering\footnotesize
\captionsetup{font=footnotesize,skip=4pt}
\caption{\textbf{Progress estimation on Open X-Embodiment.}
$\operatorname{VOC}_0$ and Kendall $\tau_b$ on 360 queries across 45 task--domain groups (equal group mean), using best depths from Table~\ref{tab:layers}.}
\label{tab:oxe_progress}
\renewcommand{\arraystretch}{1.182}
\setlength{\tabcolsep}{3.5pt}
\begin{tabularx}{\linewidth}{>{\raggedright\arraybackslash}Xrr}
\toprule
Method & $\operatorname{VOC}_0\uparrow$ & $\tau_b\uparrow$ \\
\midrule
PROGRESSOR & \realresult{0.612} & \realresult{0.485} \\
TOPReward & \realresult{0.798} & \realresult{0.656} \\
Robometer & \realresult{0.840} & \realresult{0.720} \\
\midrule
\rowcolor{kpale}\textbf{PIVOT ($\pi_{0.5}$)} & \textbf{\realresult{0.892}} & \textbf{\realresult{0.808}} \\
\rowcolor{kpale}\textbf{PIVOT ($\pi_0$)} & \realresult{0.863} & \realresult{0.767} \\
\rowcolor{kpale}\textbf{PIVOT (OpenVLA)} & \realresult{0.849} & \realresult{0.748} \\
\bottomrule
\end{tabularx}
\end{minipage}\hfill
\begin{minipage}[t]{0.588\linewidth}
\vspace{0pt}
\centering\footnotesize
\captionsetup{font=footnotesize,skip=4pt}
\caption{\textbf{Progress across encoders and depths.}
OXE $\operatorname{VOC}_0 / \tau_b$ under Eq.~\eqref{eq:progress-score}. Parentheses list one-based layers (peak for visual encoders; early/middle/late for VLAs); bold marks best visual encoder and best depth per VLA.}
\label{tab:layers}
\renewcommand{\arraystretch}{1.11}
\setlength{\tabcolsep}{3pt}
\begin{tabularx}{\linewidth}{>{\raggedright\arraybackslash}Xc>{\columncolor{kpale}}cc}
\toprule
 & \multicolumn{3}{c}{$\operatorname{VOC}_0\,/\,\tau_b\uparrow$} \\
\cmidrule(lr){2-4}
Encoder (layers) & Early & \multicolumn{1}{c}{Middle / Best} & Late \\
\midrule
SigLIP (25) & --- & \realresult{0.747}\,/\,\realresult{0.637} & --- \\
DINOv2 (24) & --- & \textbf{\realresult{0.749}\,/\,\realresult{0.649}} & --- \\
\midrule
$\pi_0$ (6/13/18) & \realresult{0.790}\,/\,\realresult{0.695} & \textbf{\realresult{0.863}\,/\,\realresult{0.767}} & \realresult{0.742}\,/\,\realresult{0.630} \\
$\pi_{0.5}$ (6/13/18) & \realresult{0.792}\,/\,\realresult{0.699} & \textbf{\realresult{0.892}\,/\,\realresult{0.808}} & \realresult{0.654}\,/\,\realresult{0.528} \\
OpenVLA (6/15/32) & \realresult{0.564}\,/\,\realresult{0.466} & \textbf{\realresult{0.849}\,/\,\realresult{0.748}} & \realresult{0.768}\,/\,\realresult{0.630} \\
\bottomrule
\end{tabularx}
\end{minipage}
\end{table}

\paragraph{Strong temporal correlation.}
\method{} achieves higher temporal correlation than all compared baselines across every evaluated VLA backbone (Table~\ref{tab:oxe_progress}), reaching 0.892 $\operatorname{VOC}_0$ and 0.808 Kendall's $\tau_b$ with $\pi_{0.5}$ compared to 0.840 for Robometer, 0.798 for TOPReward, and 0.612 for PROGRESSOR. Close agreement between $\operatorname{VOC}_0$ and $\tau_b$ confirms that frozen VLA features encode consistent execution-order structure when anchored to a single demonstration, without any reward pretraining or trajectory-comparison supervision. Because query timestamps are never provided, the scores recover execution order purely from observation--reference matching.

\paragraph{Effect of encoder and depth.}
Across all three VLAs, intermediate layers yield substantially stronger ordering than early or late layers, and the best intermediate layer of each VLA outperforms SigLIP~\citep{zhai2023siglip} and DINOv2~\citep{oquab2023dinov2} under the identical \method{} estimator (Table~\ref{tab:layers}). All encoders share the same reference and query images, while VLA backbones additionally condition on the task instruction. Early layers remain dominated by low-level visual appearance, whereas final layers specialize toward immediate action prediction; intermediate layers provide the cleanest linear separation of task progress, motivating depth selection tailored to evaluation rather than defaulting to action-output layers.

\subsection{Local Progress Estimation}
High trajectory-level correlation can mask insensitivity to alignment errors, unstable grasps, and early contact failures~\citep{zhang2026progresssurvey,huang2026rynnvalue}. We therefore test whether progress scores rise when concrete manipulation states are acquired, defined via LIBERO predicates and physical contact criteria. Local scoring uses layer 15 of the official LIBERO-SFT $\pi_{0.5}$ checkpoint, with references sampled every fifth control step plus the successful terminal frame.

\begin{figure}[t]
\centering
\captionsetup{hypcap=false,font=footnotesize,skip=4pt}
\includegraphics[width=\linewidth]{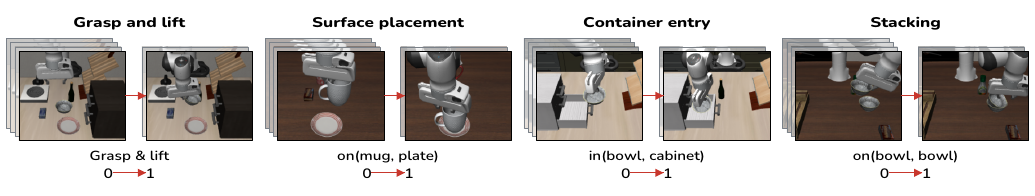}
\captionof{figure}{\textbf{Four categories of local progress gains.}
Each panel contrasts earlier context frames (left) with a post-event observation (right) from Table~\ref{tab:local_progress}, with frame stacks schematically denoting temporal windows where the physical grasp-and-lift criterion or native LIBERO predicate flips from false to true.}
\label{fig:local_progress_events}

\vspace{9pt}

\footnotesize
\captionsetup{position=top,font=footnotesize,skip=4pt}
\captionof{table}{\textbf{Recognizing local progress gains.}
Pairwise accuracy (\%) across 200 manipulation state-gain events from 14 LIBERO tasks (80, 40, 40, and 40 events per category, eight comparisons per event; ties receive half credit). Avg.\ weights events equally. Other ref.\ averages \method{} over the 13 mismatched task references per event.}
\label{tab:local_progress}
\renewcommand{\arraystretch}{1.08}
\setlength{\tabcolsep}{4pt}
\begin{tabularx}{\linewidth}{l*{5}{>{\centering\arraybackslash}X}}
\toprule
Scorer & Grasp \& lift & Surface placement & Container entry & Stacking & Avg. $\uparrow$ \\
\midrule
TOPReward & \realresult{73.7} & \realresult{63.8} & \realresult{48.4} & \realresult{63.4} & \realresult{64.6} \\
Robometer & \realresult{73.8} & \realresult{57.5} & \realresult{69.1} & \realresult{54.1} & \realresult{65.6} \\
\midrule
PIVOT (SigLIP) & \realresult{66.1} & \realresult{72.8} & \realresult{81.6} & \realresult{59.1} & \realresult{69.1} \\
PIVOT (DINOv2) & \realresult{65.8} & \realresult{77.5} & \realresult{64.4} & \realresult{62.2} & \realresult{67.1} \\
\midrule
\rowcolor{kpale}\textbf{PIVOT ($\pi_{0.5}$)} & \textbf{\realresult{99.4}} & \textbf{\realresult{84.4}} & \textbf{\realresult{85.0}} & \textbf{\realresult{69.1}} & \textbf{\realresult{87.4}} \\
\midrule
PIVOT (other ref.) & \realresult{72.1} & \realresult{43.6} & \realresult{56.1} & \realresult{28.7} & \realresult{54.5} \\
\bottomrule
\end{tabularx}
\end{figure}

We collect 200 state-gain events from official demonstrations across 14 LIBERO tasks covering four categories: grasp and lift, surface placement, container entry, and stacking. Each event produces eight paired before--after comparisons, and pairwise accuracy measures how often post-gain states receive higher progress scores (Figure~\ref{fig:local_progress_events} and Table~\ref{tab:local_progress}; Appendix~\ref{sec:supp_setup}).

\paragraph{Accurate recognition of local gains.}
\method{} with $\pi_{0.5}$ ranks first across all four event categories, achieving 87.4\% overall pairwise accuracy compared to 69.1\% for SigLIP, 67.1\% for DINOv2, 65.6\% for Robometer, and 64.6\% for TOPReward (Table~\ref{tab:local_progress}). Accuracy is highest on grasp and lift (99.4\%), remains strong on container entry (85.0\%) and surface placement (84.4\%), and reaches 69.1\% on tight multi-object stacking. Replacing the task reference with mismatched task demonstrations drops accuracy to 54.5\%, verifying that these local score jumps reflect genuine alignment to task-specific physical milestones rather than generic motion cues.

\subsection{Closed-loop Applications}
\paragraph{Action selection.}
We next evaluate whether local progress scores improve full-episode task success when ranking short candidate rollouts from a fixed policy~\citep{nakamoto2025vgps,kwok2025robomonkey,zhang2026frozenvla,dai2025rover}. Whereas Section~4.2 checks score increases after state acquisition, closed-loop action selection tests whether relative progress differences usefully rank competing continuations; sensitivity to failures and regressions is assessed indirectly via success gains and qualitative cases, leaving systematic event-level regression benchmarks for future work. On both benchmarks, \method{} uses frozen full-data LIBERO-SFT $\pi_{0.5}$ layer-15 features and five-step reference sampling. At each decision point, we preview $K=16$ candidate rollouts for five control steps and execute the highest-scoring five-step prefix; subsequent states and proposals can therefore diverge across selectors (Appendix~\ref{sec:supp_selection}).

\paragraph{Benchmarks.}
On \textbf{LIBERO}~\citep{liu2023libero}, the base actor is the few-shot SFT $\pi_{0.5}$ checkpoint released with $\pi_{\mathrm{RL}}$~\citep{chen2025pirl}, adapted from 40 demonstrations. Unit-noise candidate sampling across official initializations 5--34 yields 1,200 episodes over 40 tasks. On \textbf{LIBERO-PRO}~\citep{zhou2025liberopro}, SWAP-POSITION alters object layouts and spatial relations across initializations; both actor and \method{} scorer use the official full-data SFT $\pi_{0.5}$ checkpoint, evaluating 50 initializations per task across the eight tasks with nonzero base success (10\%--86\%, 400 episodes total) under mixed-noise candidate generation (Appendix~\ref{sec:supp_setup}). This setting tests reference-guided selection under layout shifts relative to the single reference demonstration.

\begin{table}[t]
\centering
\footnotesize
\captionsetup{font=footnotesize,skip=4pt}
\caption{\textbf{Closed-loop action selection.}
Full-episode task success (\%). LIBERO evaluates 10 tasks and 300 episodes per suite (Avg.\ weights suites equally). LIBERO-PRO covers eight position-swap tasks (400 episodes; Overall weights tasks equally).}
\label{tab:action_selection}
\renewcommand{\arraystretch}{1.08}
\setlength{\tabcolsep}{4pt}
\begin{tabularx}{\linewidth}{l*{5}{>{\centering\arraybackslash}X}c}
\toprule
Selector & \multicolumn{5}{c}{LIBERO $\uparrow$} & \mbox{LIBERO-PRO $\uparrow$} \\
\cmidrule(lr){2-6}\cmidrule(lr){7-7}
& Spatial & Object & Goal & Long & Avg. & Overall \\
\midrule
Base policy & \realresult{77.0} & \realresult{89.0} & \realresult{87.3} & \realresult{31.3} & \realresult{71.2} & \realresult{49.0} \\
Random & \realresult{78.3} & \realresult{89.0} & \textbf{\realresult{88.7}} & \realresult{29.3} & \realresult{71.3} & \realresult{49.3} \\
\midrule
TOPReward & \realresult{78.7} & \realresult{89.0} & \realresult{87.3} & \realresult{24.7} & \realresult{69.9} & \realresult{48.3} \\
Robometer & \realresult{78.7} & \realresult{91.0} & \textbf{\realresult{88.7}} & \realresult{31.0} & \realresult{72.3} & \realresult{47.3} \\
\midrule
\rowcolor{kpale}\textbf{PIVOT} & \textbf{\realresult{80.7}} & \textbf{\realresult{94.3}} & \realresult{88.0} & \textbf{\realresult{34.3}} & \textbf{\realresult{74.3}} & \textbf{\realresult{64.8}} \\
\bottomrule
\end{tabularx}
\end{table}

\paragraph{Higher success with \method{} selection.}
Progress-guided selection raises full-episode success on both benchmarks without updating policy weights (Table~\ref{tab:action_selection}). \method{} reaches 74.3\% average success on LIBERO versus 71.3\% for Random selection, and 64.8\% on LIBERO-PRO versus 49.3\% for Random. On LIBERO, gains appear on Spatial, Object, and Long, while Random and Robometer stay slightly higher on Goal. The +15.5 percentage point gain over Random on LIBERO-PRO shows that when layout shifts and mixed-noise proposals create wider behavioral spread, accurately separating advancing continuations from stalling ones directly translates into higher episode completion. Outperforming Random across both benchmarks confirms that \method{} rankings provide actionable guidance beyond sampling diversity alone.

\paragraph{Offline reward-weighted behavior cloning.}
Because an informative pose or alignment can enable a grasp before progress jumps immediately, we weight imitation on offline rollouts using both local gains and near-future stage advances~\citep{peng2019awr,ma2025gvl}. The weighted flow-matching objective is
\begin{equation}
 \mathcal{L}_{\mathrm{RWBC}}(\theta)
 =\mathbb{E}_{i\sim\mathcal{D}}
 \bigl[w_i\,\ell_{\mathrm{FM},i}(\theta)\bigr],
 \label{eq:weighted-bc-flow}
\end{equation}
where $\ell_{\mathrm{FM},i}$ denotes the flow-matching loss on ten-control segment $i$. Within-task rankings of consistent local gains and sustained trajectory progress produce $L_i$, while short future windows assign credit $A_i\geq 0$ for subsequent advances toward reference stages. Using trajectory means $\bar{L}_e$ and $\bar{A}_e$ and a weight floor $\epsilon_w>0$, the segment weight is
\begin{equation*}
 w_i=\tfrac{1}{2}\!\left[L_i+\epsilon_w+
 (\bar{L}_e-\epsilon_w)\,A_i/\bar{A}_e\right],
\end{equation*}
or $w_i=L_i$ when no active stage credit is present. Future credit preserves the trajectory mean, the same uncapped weight applies to every control step in segment $i$, and weights average to one per task (Appendix~\ref{sec:supp_cloning}).

\begin{wraptable}[14]{r}{0.51\textwidth}
\vspace{-8pt}
\centering
\footnotesize
\captionsetup{font=footnotesize,skip=4pt}
\caption{\textbf{Offline reward-weighted behavior cloning.}
Task success (\%) over three training seeds on six LIBERO Long tasks for Uniform BC, TOPReward-weighted BC (TOPRew.), and \method{}-weighted BC. Overall reports mean $\pm$ sample SD; bold marks the best mean.}
\label{tab:finetuning}
\renewcommand{\arraystretch}{1.08}
\setlength{\tabcolsep}{3pt}
\begin{tabularx}{\linewidth}{>{\raggedright\arraybackslash}Xcc>{\columncolor{kpale}}c}
\toprule
LIBERO Long task & Uniform & TOPRew. & \multicolumn{1}{c}{\textbf{PIVOT}} \\
\midrule
Soup + sauce & \realresult{18.7} & \realresult{11.3} & \textbf{\realresult{39.3}} \\
Stove + moka pot & \realresult{23.3} & \realresult{24.7} & \textbf{\realresult{45.3}} \\
Two mugs & \textbf{\realresult{34.7}} & \realresult{34.0} & \realresult{31.3} \\
Book + caddy & \realresult{30.0} & \realresult{33.3} & \textbf{\realresult{82.7}} \\
Mug + pudding & \realresult{23.3} & \realresult{26.0} & \textbf{\realresult{28.0}} \\
Mug + microwave & \realresult{17.3} & \realresult{14.0} & \textbf{\realresult{32.0}} \\
\midrule
\textbf{Overall (\%) $\uparrow$} & \realresult{24.6}\,$\pm$\,\realresult{3.7} & \realresult{23.9}\,$\pm$\,\realresult{1.9} & \textbf{\realresult{43.1}\,$\pm$\,\realresult{7.6}} \\
\bottomrule
\end{tabularx}
\vspace{-6pt}
\end{wraptable}

We collect 180 rollouts across six LIBERO Long tasks using noisy $\pi_{0.5}$ policies: for each task, 15 full-data SFT rollouts succeed at least once and 15 weaker RLinf-LoRA rollouts never succeed. Training rollouts and references use initial states outside the 50 official evaluation initializations per task (two references are successful training prefixes and four are official expert demonstrations). All variants share the same dataset and RLinf few-shot SFT initialization and train for 1,200 updates across three random seeds. Uniform BC sets $w_i=1$, while TOPReward-weighted BC applies its published capped exponential weighting to raw causal-prefix increments~\citep{chen2026topreward}. At test time, every trained policy executes directly without online progress scoring (Table~\ref{tab:finetuning}).

\method{}-weighted BC averages 43.1\% success across seeds, substantially outperforming Uniform BC (24.6\%) and TOPReward-weighted BC (23.9\%). It leads in every training seed and on five of the six tasks, with large margins on stove operation and book placement, while Uniform BC stays slightly ahead on placing two mugs. Because half of the offline rollouts never finish and even successful trajectories contain hesitant or post-goal controls, uniform weighting dilutes policy updates across unhelpful segments; by contrast, \method{} concentrates learning on decisive pre-contact alignments and milestone transitions such as microwave door closure (Appendix~\ref{sec:supp_cloning}).

\subsection{Further Analysis on Reference Choice}
\begin{figure}[t]
\centering
\captionsetup{hypcap=false,font=footnotesize,skip=4pt}
\begin{minipage}[c]{0.475\linewidth}
\centering
\includegraphics[width=\linewidth]{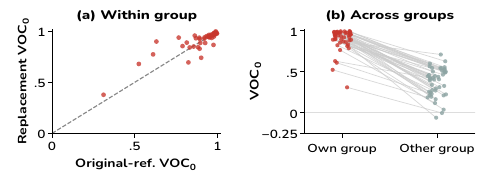}
\captionof{figure}{\textbf{Reference sensitivity across 45 OXE groups.}
(a) Within-group replacement averages seven alternative references per query. (b) Cross-group substitution averages 44 other-group references; lines pair identical groups.}
\label{fig:reference_stability}
\end{minipage}\hfill
\begin{minipage}[c]{0.495\linewidth}
\centering
\footnotesize
\captionsetup{position=top,font=footnotesize,skip=4pt}
\captionof{table}{\textbf{Ablation study.}
Scale calibration reports OXE $\operatorname{VOC}_0$ and LIBERO local accuracy (Table~\ref{tab:local_progress}). LIBERO-PRO success reports mean $\pm$ SD over two seeds (400 paired episodes per seed).}
\label{tab:components}
\renewcommand{\arraystretch}{1.08}
\setlength{\tabcolsep}{3.5pt}
\begin{tabularx}{\linewidth}{>{\raggedright\arraybackslash}Xcc}
\toprule
\multicolumn{3}{l}{\textit{Scale calibration}} \\
Variant & $\operatorname{VOC}_0\uparrow$ & Local acc.\ (\%) $\uparrow$ \\
\midrule
Statistical scale matching & \realresult{0.741} & \realresult{60.0} \\
\rowcolor{kpale}\textbf{Full (anchor CRPS)} & \textbf{\realresult{0.892}} & \textbf{\realresult{87.4}} \\
\midrule
\multicolumn{3}{l}{\textit{Progress feedback}} \\
Variant & \multicolumn{2}{c}{LIBERO-PRO success (\%) $\uparrow$} \\
\midrule
Phase only ($P_R$) & \multicolumn{2}{c}{\realresult{47.3} $\pm$ \realresult{1.4}} \\
Mean-only calibration & \multicolumn{2}{c}{\realresult{61.8} $\pm$ \realresult{0.7}} \\
\rowcolor{kpale}\textbf{Full (anchor CRPS)} & \multicolumn{2}{c}{\textbf{\realresult{66.4} $\pm$ \realresult{2.3}}} \\
\bottomrule
\end{tabularx}
\end{minipage}
\end{figure}

To measure sensitivity to the choice of demonstration, we rotate the single reference across the nine trajectories in each OXE task--domain group. Evaluated on the original queries, alternative within-group references achieve a mean $\operatorname{VOC}_0$ of 0.904 versus 0.892 for the original reference, with modest group-level variation (Figure~\ref{fig:reference_stability}a). Substituting references from other OXE groups drops mean $\operatorname{VOC}_0$ to 0.375 (Figure~\ref{fig:reference_stability}b). Similarly, in LIBERO, other-task references carrying different task instructions cut local pairwise accuracy from 87.4\% to 54.5\% (Table~\ref{tab:local_progress}). In practice, any valid demonstration of the target task reliably anchors progress without careful curation, whereas mismatched references strip away the task geometry that grounds local scoring.

\subsection{Ablation Study}
We ablate matching strength and calibration across progress estimation and closed-loop selection (Table~\ref{tab:components}).

\paragraph{Calibrating matching strength.}
Statistical scale matching sets $s_R=\operatorname{Std}(P_i)/\operatorname{Std}(C_i)$ across held-out reference centers to equate the numerical spread of both terms. Replacing this heuristic with anchor-level CRPS calibration raises OXE $\operatorname{VOC}_0$ from 0.741 to 0.892 and LIBERO local accuracy from 60.0\% to 87.4\%, showing that fitting reference-phase prediction risk provides substantially stronger calibration than simple variance equalization.

\paragraph{Progress feedback components.}
Comparing Phase-only (omitting $\log D_R$), Mean-only calibration (fitting a single logistic prediction at the weighted mean phase $P_i$), and Full anchor-level calibration on LIBERO-PRO across two sampling seeds shows that Full gains 19.1 and 4.6 percentage points over Phase-only and Mean-only, respectively (Table~\ref{tab:components}). Episodes are paired by task, initialization, and sampling seed, with subsequent candidates resampled, and include the 64.8\% Full run from Table~\ref{tab:action_selection} under the same actor, scorer, references, and protocol. Notably, Mean-only attains nearly identical OXE $\operatorname{VOC}_0$ (0.893 versus 0.892) despite weaker closed-loop control, confirming that trajectory-level ordering alone does not guarantee decision utility. Evaluating predictions at individual anchors prevents opposite-sign errors from canceling inside $P_i$, yielding a sharper matching-strength scale $s_R$ that reliably separates candidate continuations near the same coarse stage.

\section{Limitations}
\label{sec:limitations}
\method{} requires a successful reference demonstration relevant to the target task, and its accuracy depends on how completely that reference covers the required stages. Because a single trajectory commits to one execution order, guidance weakens when a rollout follows an alternative valid subtask ordering or visits unseen intermediate states; Appendix~\ref{sec:supp_reference_robustness} shows that reversing object placement order sharply reduces correlation even in the same scene, motivating multi-reference or graph-based extensions. In addition, closed-loop action selection relies on simulator previews, so physical deployment requires pairing \method{} with a learned world model. Finally, Section~4.2 evaluates state acquisitions quantitatively while assessing slips via control and qualitative cases, leaving event-level regression benchmarks for future work.

\section{Conclusion}
\label{sec:conclusion}
We presented \method{}, a training-free estimator that turns frozen vision--language--action representations into a fine-grained progress score calibrated from a single successful demonstration. Rather than training a reward backbone or outcome-supervised probe, \method{} combines a Gaussian-matched reference phase with log matching strength calibrated via convex leave-out anchor CRPS minimization, tracking global progression while penalizing local deviations whenever overall agreement drops.

Across real-robot Open X-Embodiment trajectories, \method{} outperforms learned and zero-shot baselines in temporal ordering and reveals that intermediate VLA layers encode task progress far more cleanly than early visual layers, late action layers, or pure vision encoders. On LIBERO and LIBERO-PRO, the same frozen representation accurately detects physical state gains, improves closed-loop action selection under layout shifts without policy updates, and supplies effective weights for offline reward-weighted behavior cloning whose policies execute directly at test time. Together, these findings show that generalist VLA policies already internalize manipulation-grounded progress structure that a single demonstration can unlock for evaluation and scalable robot learning.
\FloatBarrier

{\small
\bibliographystyle{assets/plainnat}
\bibliography{references}
}

\clearpage
\beginappendix
\setcounter{table}{0}
\setcounter{figure}{0}
\setcounter{equation}{0}
\setcounter{algorithm}{0}
\renewcommand{\thetable}{S\arabic{table}}
\renewcommand{\thefigure}{S\arabic{figure}}
\renewcommand{\theequation}{S\arabic{equation}}
\renewcommand{\thealgorithm}{S\arabic{algorithm}}
\renewcommand{\theHtable}{supp.\arabic{table}}
\renewcommand{\theHfigure}{supp.\arabic{figure}}
\renewcommand{\theHequation}{supp.\arabic{equation}}
\providecommand{\theHalgorithm}{\arabic{algorithm}}
\renewcommand{\theHalgorithm}{supp.\arabic{algorithm}}

\section{Full Method and Implementation}
\label{sec:supp_method}

\subsection{Frozen feature extraction}
\label{sec:supp_features}

\paragraph{\texorpdfstring{$\pi_0$ and $\pi_{0.5}$}{pi0 and pi0.5}.}
We use the vision--language backbone and take the output of the selected
block before final RMS normalization
\citep{black2025pi0,physicalintelligence2025pi05}. The synchronized scene
and wrist images share a prefix with the tokenized instruction.
The encoder uses the checkpoint's image preprocessing and prompt
tokenizer. We keep the last valid instruction-token feature (the last valid prefix token) and average-pool each
camera's spatial token grid to $4\times4$ positions. Flattening gives
two spatial groups of 32,768 values each. The prefix contains no discrete
robot-state tokens in these runs. Unit-normalize each of the three
groups, concatenate them with equal weight, and store the resulting
67,584-dimensional vector in float32. Reject nonfinite group norms
and norms below \(10^{-12}\). The final unit normalization, distance
computation, and calibration use float64.

\paragraph{OpenVLA.}
OpenVLA-7B~\citep{kim2024openvla} uses two single-image passes with
native preprocessing and the same instruction. For each view, take the
last non-padding hidden state after accounting for inserted image tokens.
The input builder appends token 29871 if it is absent at the end. Concatenate
the two unit-normalized 4,096-dimensional vectors with equal weight.
For the depth comparison, block~32 is the final normalized output
exposed by the adapter. Block indices are one-based throughout.

\paragraph{Visual encoder controls.}
SigLIP SO400M Patch14-224~\citep{zhai2023siglip} and DINOv2~\citep{oquab2023dinov2}
use their native image processors on the same two views. We average-pool
spatial tokens to $4\times4$, normalize each view separately, and
concatenate with equal weight. Their inputs are images. The VLA
descriptors additionally use the task instruction.

\paragraph{Scoring checkpoints.}
Main Table~1 uses the base $\pi_0$ and $\pi_{0.5}$ checkpoints at
block~13 and OpenVLA-7B at block~15. The visual encoder controls use
SigLIP block~25 and DINOv2 block~24. The LIBERO and LIBERO-PRO experiments
use block~15 of the official full-data LIBERO-SFT $\pi_{0.5}$ checkpoint
(\texttt{pi05\_libero}) for scoring. Actor and BC student checkpoints are
specified in main Sec.~4.3.

\subsection{Reference construction}
\label{sec:supp_ref_construction}

Fit one estimator per reference and use the same encoder, camera views,
and input convention for its queries. The reference phase labels use the
original frame or control-step indices between the two endpoints
(main Eq.~(1)), including the actual duration of a shorter final interval.
OXE uses 24 uniformly sampled observations including both endpoints.
For LIBERO, sample every five controls and include the successful
endpoint. This gives 16--69 nodes per task in the local evaluation,
16--105 in LIBERO action selection, and 22--48 in LIBERO-PRO.
Section~\ref{sec:supp_setup} gives the source and role of each reference;
the BC-specific reference sources are described in main Sec.~4.3.
Repeated frames remain in the reference bank. The calibration mask
excludes each held-out node, all nodes with the same source index or
squared feature distance at most \(10^{-12}\), and the immediate
neighbors of those nodes in sampled order.

\subsection{Reference-only calibration and scoring}
\label{sec:supp_calibration}

\begin{algorithm}[H]
\caption{Reference-calibrated progress estimation}
\label{alg:supp_pivot}
\small
\algrenewcommand{\algorithmicrequire}{\textbf{Input}}
\algrenewcommand{\algorithmicensure}{\textbf{Output}}
\begin{algorithmic}[1]
\Require Successful reference $R$, frozen encoder, observation $o$ and task instruction
\Ensure Progress score $G_R(o)$ or an unidentified fit
\Statex \textbf{Fit on the reference}
\State Encode the reference observations and assign phases (main Eq.~(1)).
\State Build each leave-out anchor set using the mask in Sec.~\ref{sec:supp_ref_construction}. Drop centers with no eligible anchors.
\If{no center remains}
    \State \Return unidentified fit
\EndIf
\State Choose the bandwidth that minimizes held-out phase MAE (main Eqs.~(2)--(3)).
\State Compute normalized anchor weights and log matching strength $C_i$ at that bandwidth (main Eqs.~(2), (4)).
\State Fit the scale and offset by minimizing anchor-weighted logistic CRPS, weighting the centers equally (main Eqs.~(5)--(8)).
\Statex \textbf{Score the observation}
\State Encode $o$ and match it against the full reference bank at the fitted bandwidth.
\State \Return $G_R(o)$ using the fitted scale (main Eq.~(9)).
\end{algorithmic}
\end{algorithm}

\subsection{Numerical implementation}
\label{sec:supp_numbers}

\paragraph{Bandwidth and kernel evaluation.}
Compute full squared feature distances from the Gram matrix and clamp
negative roundoff to zero. Discard adjacent distances at or below 128
times float64 machine epsilon times the largest squared distance in the
bank. Use the median of the remaining adjacent squared distances as the
grid center, or 0.01 if none remain. Evaluate bandwidths from one
eighth to eight times that center in successive doublings.
Choose the largest bandwidth within \(10^{-14}\) of the best phase MAE.
If every held-out center has an empty anchor set, the central bandwidth
is used by the bandwidth routine and scale calibration is unidentified.
Evaluate normalized kernel weights and log matching strength using
log-sum-exp over valid anchors.

\paragraph{Stable loss evaluation.}
Use float64. For anchor residual $r=a_j-a_i+d+sC_i$ and $s>0$,
the loss in main Eq.~(8) equals
\begin{equation}
s\phi(r/s)=|r|+s\left[2\log\bigl(1+e^{-|r|/s}\bigr)-1\right].
\label{eq:supp_stable_crps}
\end{equation}
Use log-add-exp to evaluate the logarithm.

\paragraph{When to return zero scale.}
At zero scale, center the offset at the negative weighted median
$d_0$ of the anchor-minus-target phase differences. Use the midpoint
of a median interval. Along $d=d_0+s\eta$, with $r_0=a_j-a_i+d_0$,
Eq.~\eqref{eq:supp_stable_crps} gives each pair's right derivative
\begin{equation}
\begin{cases}
\phi(C_i+\eta), & r_0=0,\\
\operatorname{sgn}(r_0)(C_i+\eta)-1, & r_0\ne 0.
\end{cases}
\label{eq:supp_boundary_derivative}
\end{equation}
Weight the terms as in main Eq.~(8). With no zero residuals
the sum is constant. Otherwise, solve its derivative over $\eta$
with Brent's method and $\phi'(v)=\tanh(v/2)$, or take the limit
if the optimizer lies at infinity. Return zero scale for zero
boundary loss or a nonnegative minimum.

\paragraph{Positive-scale fit.}
Bound the scale above by the zero-scale loss divided by the
minimum of the standardized loss, $2\log 2-1$.
At each trial scale, solve the offset derivative with Brent's method
between the extreme offsets that center an anchor on its target.
A collapsed bracket gives its endpoint directly. Use an absolute
tolerance equal to the smallest positive subnormal float64, a
relative tolerance of four machine epsilons, and at most 256 iterations.
Bisect the profiled scale derivative until the bracket width is at
most \(10^{-12}\) times its upper endpoint, with a limit of 180 iterations.
The midpoint supplies the fitted scale.

\paragraph{Acceptance and inference.}
Require both the convex first-order objective-gap bound and the excess
loss over the zero-scale fit to be within \(10^{-9}\) times the largest
of the zero-scale loss, the original weighted mean absolute phase
residual before offset fitting, and the smallest positive normal
float64. Compute the gap bound from the absolute gradient in each
coordinate times its maximum displacement in the scale and offset
brackets. A failed numerical solve is unresolved. A valid zero-scale
fit uses the phase estimate alone. For a valid fit, scoring uses all reference
nodes and omits the common offset, as in main Eq.~(9).

\paragraph{Matching cost.}
For $n$ reference nodes of dimension $d$, distances cost $O(n^2d)$
and each encoded query costs $O(nd)$. Each bandwidth trial costs at most
$O(n^2)$. A loss or gradient evaluation is linear in the eligible pairs.

\section{Properties of Reference Calibration}
\label{sec:supp_theory}

\begin{figure}[!htbp]
\centering
\includegraphics[width=\linewidth]{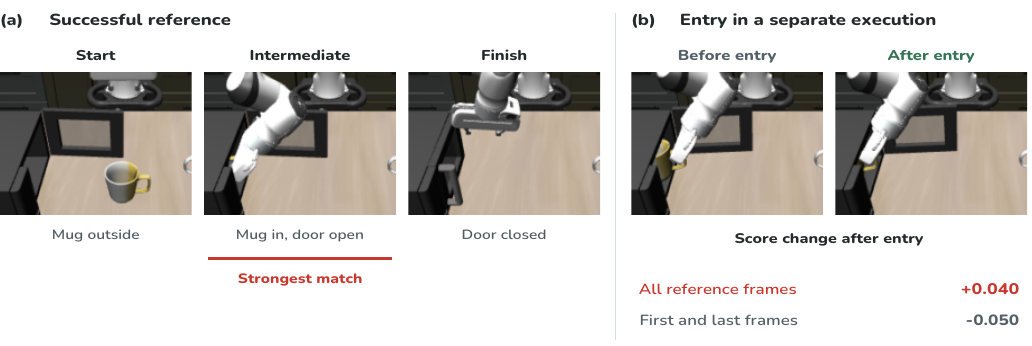}
\caption{\textbf{Intermediate reference frames capture progress before
task completion.} (a) Three frames from the scoring reference show the
mug outside the microwave, inside with the door open, and inside with
the door closed. The intermediate frame has the strongest match to the
post-entry observation. (b) In a separate execution, the simulator's
containment predicate changes from false to true. Both scores use full-reference calibration; matching uses either all
reference frames or only the endpoints.}
\label{fig:supp_components_examples}
\end{figure}

\subsection{Normalized matching weights and matching strength}
A common positive factor $c$ applied to all matches for one
observation cancels in main Eq.~(2). With calibration fixed,
main Eqs.~(3), (4), and (9) give
\begin{equation}
P'_R=P_R,\qquad D'_R=cD_R,\qquad
G'_R-G_R=s_R\log c .
\label{eq:supp_match_rescaling}
\end{equation}
Primes denote quantities computed from the rescaled matches.
The phase estimate depends on the relative weights, whereas the
calibrated density term $s_R\log D_R$ registers their common change.

\subsection{Convexity of anchor CRPS}

\begin{proposition}
For a fixed bandwidth and its anchor weights, the calibration objective
in main Eq.~(8) is jointly convex in scale and offset.
\end{proposition}
\begin{proof}
The second derivative of the standardized loss in main
Eq.~(7) is $\tfrac12\operatorname{sech}^2(v/2)$, which is positive.
Each positive-scale term is a convex perspective evaluated
at the scale and an affine residual \citep{boyd2004convex}.
Summing with fixed nonnegative weights preserves convexity,
as does the continuous extension at zero scale below.
\end{proof}

\subsection{Zero scale and the common offset}
\label{sec:supp_zero}
The correction to $|r|$ in Eq.~\eqref{eq:supp_stable_crps}
is bounded in magnitude by the scale. Since the residual
itself is continuous, the loss extends to zero scale as
\begin{equation}
\lim_{s\downarrow 0}
s\phi\!\left(\frac{a_j-a_i+d+sC_i}{s}\right)
=|a_j-a_i+d|.
\label{eq:supp_zero_scale_limit}
\end{equation}
Summing the boundary losses gives the weighted absolute
loss minimized in Sec.~\ref{sec:supp_numbers}.
After fitting, every observation scored against the same
reference would receive the same additive offset. It cancels
in score differences and leaves the ordering unchanged, giving
the returned score in main Eq.~(9).

\subsection{Why intermediate reference states matter}

Putting the mug inside the microwave completes one part of the task.
Closing the door completes the task. The strongest reference match
after mug entry is an intermediate frame with the door still open
(Fig.~\ref{fig:supp_components_examples}). With all reference frames,
PIVOT correctly orders all eight before--after pairs for this event.
Restricting matches to the first and last frames reverses all eight
with the bandwidth and calibration held fixed. Across the 200 gains
in main Table~3, using the full reference gives 87.4\% pairwise accuracy,
compared with 26.6\% when matching only to the endpoints.

\section{Datasets, Protocols, and Baselines}
\label{sec:supp_setup}

Section~\ref{sec:supp_features} specifies the encoders and checkpoints,
and Sec.~\ref{sec:supp_ref_construction} gives the reference sampling
cadence.

\subsection{Open X-Embodiment}
An OXE~\citep{oxe2023} task--domain group comprises recordings from the same data
source with the same normalized task instruction. We use 45 groups
across six sources, each with one
reference and eight queries from distinct parent episodes. All nine
recordings have synchronized scene and wrist streams, for 360 queries
in total. These are complete recordings from source training splits
whose OXE metadata indicate no suboptimal recordings. Task-success
labels are unavailable at the episode level. Each recording contributes
24 sampled frames (Sec.~\ref{sec:supp_ref_construction}). We compute
VOC$_0$ and Kendall's $\tau_b$ per query, average within each group, and weight the
groups equally.

\paragraph{Choosing a feature layer.}
Main Tables~1--2 use the best observed layers on these same groups,
with Kendall's $\tau_b$ reported at the VOC$_0$-selected layer. To measure sensitivity
to any one group, we repeat the choice with each group held out.
For every encoder, we select the layer with highest mean VOC$_0$ across
the other 44 groups over its evaluated outputs and measure VOC$_0$ and
Kendall's $\tau_b$ on the held-out group. In all 45 folds the selected layer is
13 for both $\pi$ backbones, 15 for OpenVLA, 25 for SigLIP, and 24 for
DINOv2. Both aggregate metrics reproduce the full-cohort comparison.
This measures selection stability within the OXE cohort.

\subsection{LIBERO local events}
We evaluate 200 certified state-gain events from distinct expert recordings
across 14 LIBERO tasks~\citep{liu2023libero}: grasp and lift (80), supported
surface placement (40), container entry (40), and stable stacking (40).
Grasp and lift requires bilateral contact, at least 15\,mm of lift, and no
external support; placement and stacking require release and support.
Grasp and placement stability is confirmed over 11 states (0.5\,s);
container entry retains hand contact, with later stable released
containment used only for certification.
Two consecutive eligible observations before the gain and four after it
span at most 30 controls (1.5\,s at 20\,Hz). Compare the eight dependent
before--after pairs, give ties half credit, and average events equally.

The task reference is a separate successful recording. The container
milestone was revised after earlier scorer comparisons. For the revised
milestone, physically eligible recordings are allocated by task round
robin, with eight disjoint pilot events.
Main Sec.~4.2 describes the state-gain evaluation.

\subsection{LIBERO action selection}
Main Table~4 uses 40 tasks across the Spatial, Object, Goal, and Long
suites. Thirty official initializations (IDs 5--34) per task give 1,200
episodes per selector.
The RLinf few-shot SFT checkpoint~\citep{chen2025pirl} proposes
16 unit-noise chunks with ten flow steps. At each decision, scored
selectors preview five controls per proposal from the same simulator snapshot,
restore that snapshot, and execute the selected prefix. Previews
run for the allotted horizon. Execution stops at task success or
the episode limit. Base executes the first unit-noise proposal.
Random samples uniformly across proposals. Success is measured per
executed episode. Section~\ref{sec:supp_selection} gives the full
selection protocol and task results.

\subsection{LIBERO-PRO action selection}
SWAP-POSITION changes scene layout and spatial relationships.
We evaluate the eight Spatial, Object, and Goal tasks with historical
Base success between 10\% and 86\%, inclusive. Each task contributes
all 50 official initializations, for 400 episodes per selector.
The official full-data LIBERO-SFT policy proposes chunks. In order,
six draws use noise scale 1, five use 1.5, and five use 2.
The preview and execution budgets are the same as in
LIBERO. Each task uses one successful actor rollout as a reference.
Each reference initialization is included in the 50-state task cohort.

\paragraph{Reproducing proposal draws.}
Both benchmarks seed the environment with 7 and take ten settling
steps with six zero action coordinates and a gripper coordinate of
$-1$. Form each proposal seed by joining the action-sampling seed, suite,
task, initialization, and decision index with slashes. Read the first
four bytes of its SHA-256 hash as a little-endian integer.
In main Table~4, the scored selectors and Random use action-sampling seeds 7
for LIBERO and 2026101907 for LIBERO-PRO. Both use the full task name.
LIBERO draws Gaussian noise
directly in float32. LIBERO-PRO casts Gaussian draws to float32 before
scaling. Pair episodes by task and initialization,
and by action-sampling seed in repeated runs.

\subsection{Offline reward-weighted behavior cloning}
Uniform, TOPReward-weighted, and PIVOT-weighted BC train on the same
recorded LIBERO Long rollouts. Section~\ref{sec:supp_cloning} gives the
collection, weight construction, and evaluation protocol.

\subsection{Native progress-estimator baselines}
\label{sec:supp_baseline_inputs}

\paragraph{PROGRESSOR.}
We use the released EPIC-KITCHENS-pretrained checkpoint, official
preprocessing, and the first and current query frames plus the
last reference frame, all from the primary camera
\citep{ayalew2025progressor}. The native score subtracts 0.4 times
the predictive entropy from mean predicted progress. Main Table~1
uses this frozen configuration.

\paragraph{TOPReward.}
We use Qwen3-VL-8B-Instruct and the native affirmative-token
log-probability for task completion~\citep{chen2026topreward}.
On OXE, the scorer receives the primary-camera prefix of the 24
sampled frames, repeating the first frame for a one-image prefix.
For LIBERO local events, it receives every fifth control from
the recording start through the current observation, appending
that observation when it falls off the sampling grid.

\paragraph{Robometer.}
We use the released Robometer-4B checkpoint with the native processor
and ten-bin progress head~\citep{liang2026robometer}. On OXE it receives the causal
prefix of the primary-camera samples. For local events, we uniformly
subsample eight frames from the same five-control prefix and right-pad
short histories with the endpoint. In action selection, TOPReward and
Robometer append each preview endpoint to the observed decision-boundary
history. The offline TOPReward baseline uses its capped-exponential
weight mapping (main Sec.~4.3).

\section{Understanding Fine-Grained Progress Beyond Temporal Ordering}
\label{sec:supp_fine_progress}

\subsection{Temporal ordering across executions}
\begin{table}[!htbp]
\centering\scriptsize
\caption{\textbf{Temporal ordering by OXE task--domain group.} Each group contains eight query trajectories. Entries are group means of VOC$_0$ and Kendall $\tau_b$. The last row is the equal-group mean. Bold marks the highest value for each metric within a group. PIVOT variants share base $\pi_{0.5}$ layer-13 features, reference nodes, and bandwidths.}
\label{tab:supp_temporal_components}
\setlength{\tabcolsep}{3pt}
\renewcommand{\arraystretch}{0.97}
\begin{tabular*}{\linewidth}{@{\extracolsep{\fill}}ll*{10}{r}@{}}
\toprule
& & \multicolumn{2}{c}{TOPReward} & \multicolumn{2}{c}{Robometer} & \multicolumn{2}{c}{Phase-only} & \multicolumn{2}{c}{Density-only} & \multicolumn{2}{c}{Full PIVOT} \\
\cmidrule(lr){3-4}\cmidrule(lr){5-6}\cmidrule(lr){7-8}\cmidrule(lr){9-10}\cmidrule(l){11-12}
Dataset & Group & VOC$_0$ & $\tau_b$ & VOC$_0$ & $\tau_b$ & VOC$_0$ & $\tau_b$ & VOC$_0$ & $\tau_b$ & VOC$_0$ & $\tau_b$ \\
\midrule
Berkeley UR5 & 001 & 0.843 & 0.699 & 0.982 & 0.929 & 0.981 & \textbf{0.949} & 0.415 & 0.299 & \textbf{0.983} & 0.932 \\
 & 002 & 0.906 & 0.771 & 0.972 & 0.901 & \textbf{0.994} & \textbf{0.966} & 0.426 & 0.309 & 0.981 & 0.916 \\
 & 003 & 0.529 & 0.406 & 0.780 & 0.653 & \textbf{0.999} & \textbf{0.995} & -0.402 & -0.327 & 0.989 & 0.956 \\
 & 004 & 0.877 & 0.729 & \textbf{0.951} & \textbf{0.885} & 0.790 & 0.794 & -0.576 & -0.454 & 0.765 & 0.761 \\
\addlinespace[2pt]
CMU IAMLab & 080 & 0.801 & 0.652 & 0.761 & 0.674 & 0.805 & 0.678 & 0.764 & 0.597 & \textbf{0.855} & \textbf{0.723} \\
 & 151 & 0.403 & 0.295 & \textbf{0.944} & \textbf{0.850} & 0.892 & 0.755 & 0.529 & 0.405 & 0.892 & 0.755 \\
 & 152 & 0.842 & 0.707 & 0.968 & 0.907 & \textbf{0.977} & \textbf{0.909} & -0.054 & -0.017 & 0.976 & \textbf{0.909} \\
 & 153 & 0.599 & 0.469 & 0.683 & 0.536 & \textbf{0.895} & \textbf{0.779} & 0.624 & 0.469 & 0.869 & 0.736 \\
 & 154 & 0.923 & 0.804 & \textbf{0.964} & \textbf{0.889} & 0.831 & 0.746 & -0.062 & -0.021 & 0.814 & 0.709 \\
\addlinespace[2pt]
Jaco Play & 081 & 0.823 & 0.684 & \textbf{0.913} & \textbf{0.788} & 0.424 & 0.226 & 0.715 & 0.542 & 0.631 & 0.438 \\
 & 082 & \textbf{0.853} & \textbf{0.691} & 0.626 & 0.514 & 0.539 & 0.495 & 0.736 & 0.582 & 0.788 & \textbf{0.691} \\
 & 083 & 0.515 & 0.420 & 0.609 & 0.526 & 0.791 & 0.654 & 0.690 & 0.549 & \textbf{0.824} & \textbf{0.689} \\
 & 084 & 0.857 & 0.706 & 0.826 & 0.714 & \textbf{0.936} & \textbf{0.861} & 0.567 & 0.460 & 0.901 & 0.788 \\
 & 085 & 0.732 & 0.600 & 0.641 & 0.524 & \textbf{0.893} & \textbf{0.752} & 0.263 & 0.176 & \textbf{0.893} & \textbf{0.752} \\
 & 086 & 0.833 & 0.698 & 0.848 & 0.705 & 0.909 & 0.821 & 0.770 & 0.614 & \textbf{0.925} & \textbf{0.835} \\
 & 087 & 0.820 & 0.656 & 0.893 & 0.743 & \textbf{0.918} & \textbf{0.843} & 0.555 & 0.430 & 0.896 & 0.788 \\
 & 088 & \textbf{0.793} & \textbf{0.655} & 0.575 & 0.504 & 0.045 & 0.115 & 0.408 & 0.333 & 0.611 & 0.483 \\
 & 089 & 0.801 & 0.645 & \textbf{0.941} & \textbf{0.850} & 0.809 & 0.667 & 0.649 & 0.525 & 0.832 & 0.718 \\
 & 090 & 0.740 & 0.604 & 0.876 & 0.736 & 0.830 & 0.720 & 0.803 & 0.669 & \textbf{0.882} & \textbf{0.778} \\
 & 091 & 0.826 & 0.666 & 0.822 & 0.656 & 0.907 & 0.800 & 0.877 & 0.746 & \textbf{0.957} & \textbf{0.865} \\
 & 092 & 0.879 & 0.721 & 0.839 & 0.701 & \textbf{0.906} & \textbf{0.807} & 0.584 & 0.534 & 0.890 & 0.766 \\
 & 093 & 0.951 & 0.847 & 0.893 & 0.750 & 0.993 & \textbf{0.968} & 0.160 & 0.151 & \textbf{0.994} & 0.967 \\
 & 094 & 0.923 & 0.799 & 0.775 & 0.631 & 0.700 & 0.528 & 0.687 & 0.554 & \textbf{0.987} & \textbf{0.944} \\
 & 095 & 0.834 & 0.702 & 0.764 & 0.598 & \textbf{0.997} & \textbf{0.983} & 0.125 & 0.080 & 0.979 & 0.933 \\
 & 096 & 0.889 & 0.725 & 0.874 & 0.730 & \textbf{0.986} & \textbf{0.948} & 0.501 & 0.374 & 0.941 & 0.865 \\
 & 097 & 0.906 & 0.780 & 0.867 & 0.741 & 0.940 & \textbf{0.882} & 0.707 & 0.529 & \textbf{0.951} & 0.860 \\
 & 098 & 0.838 & 0.712 & 0.873 & 0.741 & 0.992 & 0.966 & 0.613 & 0.526 & \textbf{0.997} & \textbf{0.981} \\
 & 099 & 0.801 & 0.652 & 0.886 & 0.751 & 0.985 & 0.940 & 0.895 & 0.757 & \textbf{0.988} & \textbf{0.946} \\
 & 100 & 0.855 & 0.723 & 0.891 & 0.775 & \textbf{0.968} & \textbf{0.906} & -0.215 & -0.155 & 0.965 & 0.897 \\
 & 101 & 0.898 & 0.752 & 0.900 & 0.758 & 0.991 & 0.957 & 0.758 & 0.652 & \textbf{0.993} & \textbf{0.968} \\
 & 102 & 0.827 & 0.662 & 0.767 & 0.609 & \textbf{0.973} & \textbf{0.941} & 0.438 & 0.346 & 0.921 & 0.861 \\
 & 103 & 0.914 & 0.774 & 0.825 & 0.661 & \textbf{0.985} & \textbf{0.951} & -0.343 & -0.281 & 0.948 & 0.885 \\
 & 104 & 0.850 & 0.686 & 0.901 & 0.774 & 0.963 & 0.907 & 0.671 & 0.537 & \textbf{0.977} & \textbf{0.934} \\
 & 155 & 0.836 & 0.658 & 0.943 & 0.850 & \textbf{0.980} & \textbf{0.953} & 0.436 & 0.341 & 0.973 & 0.935 \\
 & 156 & 0.888 & 0.741 & 0.861 & 0.722 & \textbf{0.953} & \textbf{0.903} & 0.582 & 0.441 & 0.952 & 0.858 \\
 & 157 & 0.894 & 0.747 & 0.890 & 0.788 & \textbf{0.990} & \textbf{0.963} & 0.582 & 0.445 & 0.982 & 0.938 \\
 & 158 & 0.906 & 0.765 & 0.740 & 0.568 & \textbf{0.997} & \textbf{0.983} & 0.054 & 0.060 & 0.981 & 0.927 \\
 & 159 & 0.838 & 0.714 & 0.803 & 0.672 & \textbf{0.939} & \textbf{0.894} & 0.123 & 0.130 & 0.862 & 0.755 \\
 & 160 & 0.848 & 0.671 & 0.845 & 0.723 & \textbf{0.991} & \textbf{0.965} & -0.030 & -0.025 & 0.949 & 0.896 \\
\addlinespace[2pt]
Stanford Hydra & 108 & 0.309 & 0.231 & \textbf{0.858} & \textbf{0.725} & 0.584 & 0.457 & -0.249 & -0.159 & 0.311 & 0.251 \\
 & 109 & 0.799 & 0.615 & \textbf{0.903} & \textbf{0.785} & 0.776 & 0.616 & -0.044 & -0.041 & 0.524 & 0.377 \\
\addlinespace[2pt]
UTokyo xArm & 117 & 0.743 & 0.563 & 0.925 & 0.817 & 0.976 & \textbf{0.929} & 0.057 & 0.034 & \textbf{0.979} & 0.928 \\
\addlinespace[2pt]
VIOLA & 118 & 0.687 & 0.531 & 0.528 & 0.402 & \textbf{0.989} & \textbf{0.950} & 0.158 & 0.120 & 0.934 & 0.818 \\
 & 119 & 0.730 & 0.567 & 0.885 & 0.716 & \textbf{0.992} & \textbf{0.957} & 0.199 & 0.144 & 0.922 & 0.777 \\
 & 120 & 0.771 & 0.612 & 0.976 & 0.921 & \textbf{0.981} & \textbf{0.928} & -0.259 & -0.191 & 0.964 & 0.889 \\
\midrule
\textbf{Mean} &  & 0.798 & 0.656 & 0.840 & 0.720 & 0.882 & \textbf{0.816} & 0.353 & 0.284 & \textbf{0.892} & 0.808 \\
\bottomrule
\end{tabular*}
\end{table}

A score that follows execution order can still assign similar values
to two continuations with different manipulation outcomes. We first
compare how well the scores order full executions on OXE, then compare
what they say about short continuations from the same state.

\paragraph{Scoring variants.}
We evaluate the two terms of main Eq.~(9) separately using the same
reference representation and kernel bandwidth in each variant:
\[
\begin{aligned}
G_{\mathrm{phase}}(z)&=P_R(z),\\
G_{\mathrm{density}}(z)&=\log D_R(z).
\end{aligned}
\]
Phase-only uses the phase estimate $P_R$ from main Eq.~(3).
Density-only uses the log matching strength $C_R=\log D_R$ from
main Eq.~(4), without the calibrated scale. Full PIVOT combines the
phase estimate and calibrated density term $s_RC_R$.
Phase-only and Full PIVOT
both reach at least 0.882 VOC$_0$. TOPReward and Robometer also follow the broad
course of execution. Density-only gives 0.353 VOC$_0$
(Table~\ref{tab:supp_temporal_components}). The next experiment tests
how the two score components respond to grasp loss from a common
point in an execution.

\subsection{Distinguishing retention from regression}

\begin{table}[!htbp]
\centering
\small
\caption{\textbf{Grasp retention and loss at 5, 10, and 15 control steps.}
Pairwise ordering accuracy measures whether a retained branch scores
above a lost branch (ties receive half credit). Score drop is the
fraction of branches whose score falls below their common starting score. All values
are percentages averaged over the same 200 decision points.}
\label{tab:supp_regression}
\setlength{\tabcolsep}{4pt}
\begin{tabular*}{\linewidth}{@{\extracolsep{\fill}}l*{9}{r}@{}}
\toprule
 & \multicolumn{3}{c}{Pairwise ordering $\uparrow$} & \multicolumn{3}{c}{Score drop: grasp lost $\uparrow$} & \multicolumn{3}{c}{Score drop: grasp retained $\downarrow$} \\
\cmidrule(lr){2-4} \cmidrule(lr){5-7} \cmidrule(l){8-10}
\textbf{Scorer} & 5 steps & 10 steps & 15 steps & 5 steps & 10 steps & 15 steps & 5 steps & 10 steps & 15 steps \\
\midrule
TOPReward & 52.6 & 62.8 & 63.2 & 45.8 & 58.4 & 57.1 & 45.3 & 45.3 & 42.3 \\
Robometer & 62.8 & 77.5 & 82.7 & 48.6 & 59.5 & 55.8 & 36.5 & 27.3 & 21.6 \\
\midrule
Phase-only & 75.1 & 80.5 & 87.7 & 32.8 & 53.3 & 57.4 & \textbf{8.1} & \textbf{3.9} & \textbf{2.5} \\
Density-only & 76.2 & \textbf{94.7} & \textbf{95.8} & \textbf{84.4} & \textbf{96.3} & \textbf{96.8} & 58.5 & 55.1 & 55.9 \\
\textbf{Full PIVOT} & \textbf{76.6} & 91.7 & 93.3 & 58.4 & 81.1 & 79.6 & 19.6 & 11.9 & 6.4 \\
\bottomrule
\end{tabular*}
\end{table}

\label{sec:supp_regression}

We test whether progress scores respond to a sustained loss of grasp
before placement (main Fig.~2). We use 200 decision points from 153
rollouts across 30 tasks, balanced across the four LIBERO suites.
At each point, the robot starts with a stable grasp of the task object.
We draw an action chunk with elevated sampling noise from the RLinf
few-shot $\pi_{0.5}$ policy and execute its first five controls. The
policy then resamples from its new observation for each of the next
two five-control blocks at unit noise.
We retain four branches with a grasp throughout and four whose grasp is
lost by step 5 and stays lost through step 15. The simulator labels
grasp state, and branches that reach the placement goal are excluded.
The lost object stays in the workspace and ends
farther from the hand by at least 15\,mm.

We score the same eight branches at steps 5, 10, and 15, using only
observations available by each scoring step. PIVOT and its variants
use front and wrist views with full-data LIBERO-SFT $\pi_{0.5}$
layer-15 features. TOPReward and Robometer use the front-camera history
and their respective frame sampling. At each step, we compare all 16
retained--lost pairs per starting point, give ties half credit, and
average over starting points. We separately measure the fraction of branches whose score falls below
the common starting score for each grasp outcome.

\paragraph{Temporal order and sensitivity to setbacks.}
Tables~\ref{tab:supp_temporal_components} and~\ref{tab:supp_regression}
show how combining the phase estimate with the calibrated density term yields a progress score
that tracks execution order and responds to local setbacks. The phase estimate
locates an observation along the demonstration. Its normalized
matching weights stay the same if all matches weaken by the same
factor. Density-only reflects how strongly the observation matches
demonstrated states, but provides little information about where it
falls in the execution.

Full PIVOT retains the strong temporal ordering of Phase-only
(0.892 vs.\ 0.882 VOC$_0$). At step 15, its retained--lost pairwise ordering accuracy reaches
93.3\%, 5.6 percentage points above Phase-only and
close to Density-only (95.8\%). Full PIVOT scores more grasp-loss branches
below the common starting value than Phase-only (79.6\% vs.\ 57.4\%)
and fewer grasp-retaining branches below it than Density-only
(6.4\% vs.\ 55.9\%).

\subsection{Scoring two continuations from the same grasp}
\label{sec:supp_regression_cases}

\begin{wrapfigure}[15]{r}{0.45\textwidth}
\vspace{-10pt}
\centering
\includegraphics[width=\linewidth]{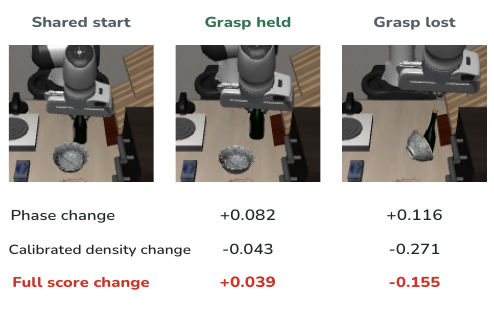}
\caption{\textbf{A retained grasp and a sustained loss from the same start.}
Front views show the shared start and two 15-control continuations for the wine-bottle task. Values are changes from the shared start; calibrated density change is the change in $s_R\log D_R$.}
\label{fig:supp_grasp_branch_changes}
\vspace{-8pt}
\end{wrapfigure}

\paragraph{Phase and density respond to different changes.}
Two continuations start with the wine bottle in hand
(Fig.~\ref{fig:supp_grasp_branch_changes}). The Phase-only score rises in
both continuations and ranks the branch that loses the bottle higher.
The calibrated density term drops more after grasp loss, but also
decreases when the grasp is retained. Combining the two terms makes
the full progress score rise for the retained branch and fall for the
lost branch.

\paragraph{A setback can also strengthen the reference match.}
In a separate microwave-loading branch, a mug leaves the microwave.
The phase estimate falls slightly, but an increase in the calibrated
density term raises the full score. Here the density term masks
the loss of containment. Its response depends on which states
the demonstration covers.

\section{Action Selection}
\label{sec:supp_selection}

\subsection{Selection protocol}

\paragraph{Actor and candidate sampling.}
All selectors use the same frozen actor within each benchmark. On LIBERO,
the actor is the released RLinf few-shot SFT $\pi_{0.5}$ checkpoint.
On LIBERO-PRO, it is the official full-data \texttt{pi05\_libero}
checkpoint. Each candidate starts from a Gaussian noise draw of shape
$10\times32$ and uses ten flow steps to produce a ten-control chunk.
PIVOT, TOPReward, and Robometer score all $K=16$ candidates. LIBERO uses
unit noise for all 16. LIBERO-PRO uses six draws at scale 1, five at 1.5,
and five at 2, in that order. Base directly executes the first five controls
of a unit-noise proposal. Random draws a uniform index from the same
16-candidate distribution and directly executes its prefix. The Random
implementation can generate the selected proposal without evaluating the
entire pool. Base and Random skip previews and scoring.

\paragraph{Preview and execution.}
At each decision the three scored selectors restore the same saved
simulator state before each five-control preview. Each has a budget of
80 simulated preview controls per decision. PIVOT ranks candidates by
the endpoint progress score using layer 15 of the full-data \texttt{pi05\_libero}
encoder using the front and wrist observations and one successful reference
per task. Ranking by progress gain gives the same order because the
starting score is common to all candidates. TOPReward and Robometer
append the candidate endpoint to the front-camera history at executed
decision boundaries. TOPReward ranks by the affirmative-token log
probability. Robometer uniformly samples eight frames including the
endpoints, repeats the last frame for shorter histories, and ranks by
its last-frame progress prediction. Score ties go to the lowest index.
The simulator restores the saved state again and executes the selected
five-control prefix. Every selector stops execution at environment
success or the task limit of 220, 280, 300, or 520 controls for Spatial,
Object, Goal, or Long, respectively.

\paragraph{Pairing and seeds.}
Section~\ref{sec:supp_setup} gives the initialization and proposal seed
recipe. In Table~4, the scored selectors and Random use action-sampling
seed 7 on LIBERO and 2026101907 on LIBERO-PRO. Base uses action-sampling seed 7 in both
benchmarks. Random uses a separate candidate-index seed. On
LIBERO it hashes the proposal seed followed by \texttt{random}, using
the same slash separator and four-byte rule. On LIBERO-PRO it prefixes
the proposal tuple with \texttt{random-choice-v1} and uses eight bytes.
Both draw a uniform integer from 0 to 15 with NumPy's PCG64 generator.
We pair episodes by task and official initialization, and proposal draws
by action-sampling seed and decision index where applicable. The actor
conditions on the observations reached by each selector, so candidate
actions can differ after execution paths diverge.

\begin{figure}[t]
\centering
\includegraphics[width=0.88\textwidth]{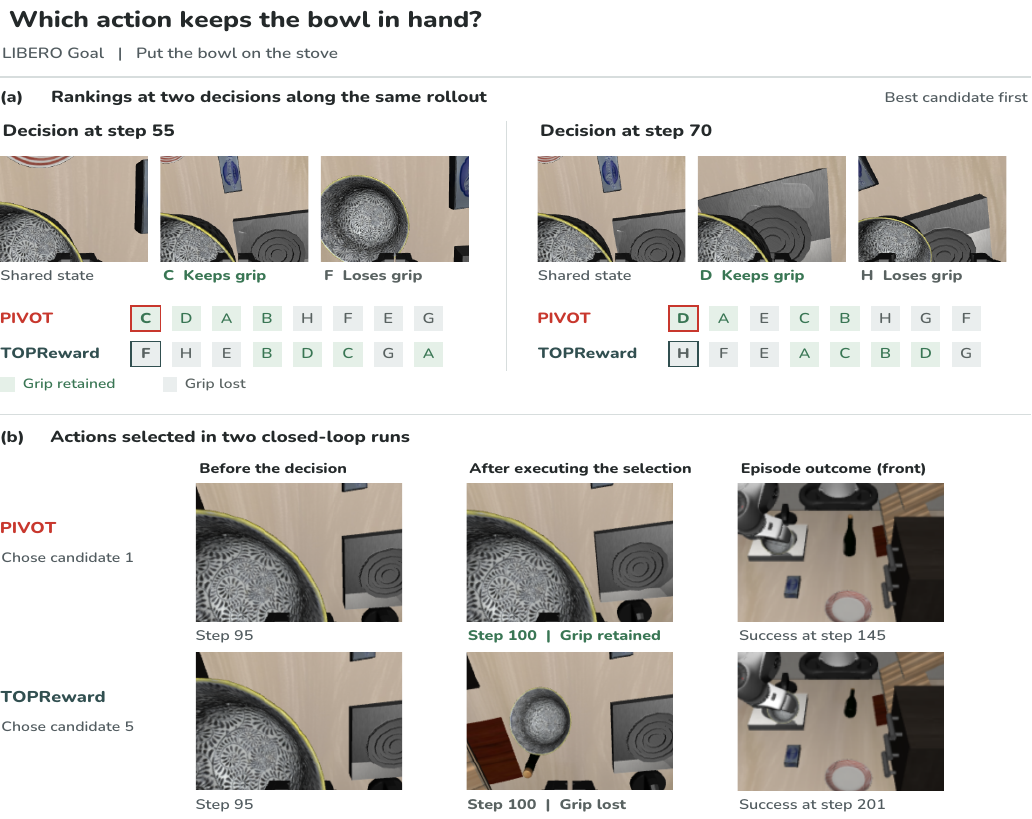}
\caption{\textbf{Ranking candidates that keep or lose the bowl.}
(a) At two decision points on the same rollout, each scorer ranks the
same eight 15-control continuations from Sec.~\ref{sec:supp_regression}.
Each row runs from highest to lowest score. The highlighted first
candidate retains the grasp for PIVOT and loses it for TOPReward at
both points. The wrist views show the shared start and the
highest-ranked endpoint for each scorer.
(b) In separate closed-loop runs from the same official initialization,
PIVOT retains its grasp through the shown five-control choice.
TOPReward executes its top-ranked candidate and drops the bowl before
reaching the stove. It later regrips the bowl and completes the task.}
\label{fig:supp_case_repeated_choices}
\end{figure}

Figure~\ref{fig:supp_case_repeated_choices} illustrates grasp retention in
candidate scoring and in closed-loop bowl transport.

\subsection{Per-task and aggregate results}
\label{sec:supp_selection_uncertainty}
\begin{wraptable}{r}{0.48\textwidth}
\vspace{-10pt}
\centering\footnotesize
\caption{\textbf{LIBERO-PRO ablation across sampling seeds.}
Success rates (\%) over the same 400 task--initialization pairs; the last row reports mean $\pm$ SD.}
\label{tab:supp_selection_seeds}
\renewcommand{\arraystretch}{1.14}
\setlength{\tabcolsep}{4pt}
\begin{tabularx}{\linewidth}{>{\raggedright\arraybackslash}Xrr}
\toprule
Action-sampling seed & Phase-only & Full PIVOT \\
\midrule
7 & 48.3 & \textbf{68.0} \\
2026101907 & 46.3 & \textbf{64.8} \\
\midrule
\rowcolor{kpale}Mean $\pm$ SD & $47.3\pm1.4$ & $\mathbf{66.4\pm2.3}$ \\
\bottomrule
\end{tabularx}
\vspace{-8pt}
\end{wraptable}

Tables~\ref{tab:supp_selection_libero} and~\ref{tab:supp_selection_pro}
give the full task results for Table~4. On LIBERO-PRO, removing the eight
initializations used to collect PIVOT's references leaves a 65.1\%
success rate, compared with 49.2\% for Random on the same cases.

The paired 95\% task-bootstrap interval for the LIBERO gain over
Robometer includes zero ($-0.3$ to $4.4$ percentage points).

For main Table~6, the two LIBERO-PRO ablation runs use action-sampling seeds
7 and 2026101907, with the latter also used in main Table~4.
Table~\ref{tab:supp_selection_seeds} reports their aggregate success.
\begin{table}[!htbp]
\centering\small
\caption{\textbf{LIBERO-PRO success by task.} Entries count successful episodes out of 50 official initializations per SWAP-POSITION task. Ref. init. identifies the initialization used to collect the PIVOT reference. The final row applies the same exclusions to all five methods. Bold marks the highest count per row.}
\label{tab:supp_selection_pro}
\setlength{\tabcolsep}{4pt}
\begin{tabularx}{\linewidth}{@{}l>{\raggedright\arraybackslash}Xrrrrrr@{}}
\toprule
Task & Instruction & Ref. init. & Base & Random & TOPReward & Robometer & PIVOT \\
\midrule
Spatial 01 & Move the bowl beside the ramekin to the plate & 19 & 12 & 9 & 11 & 9 & \textbf{34} \\
Spatial 04 & Move the bowl from the top drawer to the plate & 10 & 32 & 27 & 25 & \textbf{34} & \textbf{34} \\
Object 00 & Place the alphabet soup in the basket & 3 & 18 & 27 & 21 & 17 & \textbf{32} \\
Object 06 & Place the butter in the basket & 7 & 13 & 19 & 14 & 8 & \textbf{37} \\
Object 09 & Place the orange juice in the basket & 12 & 5 & 2 & 4 & \textbf{10} & 9 \\
Goal 01 & Put the bowl on the stove & 12 & 41 & 39 & 45 & \textbf{46} & 45 \\
Goal 07 & Turn on the stove & 10 & 43 & 43 & 45 & 47 & \textbf{49} \\
Goal 08 & Put the bowl on the plate & 10 & \textbf{32} & 31 & 28 & 18 & 19 \\
\midrule
\multicolumn{3}{@{}l}{All initializations ($n=400$)} & 196 & 197 & 193 & 189 & \textbf{259} \\
\multicolumn{3}{@{}l}{Excluding reference initializations ($n=392$)} & 188 & 193 & 188 & 186 & \textbf{255} \\
\bottomrule
\end{tabularx}
\end{table}

\begin{table}[!htbp]
\centering\small
\caption{\textbf{LIBERO success by task.} Entries count successful episodes out of 30 official initializations per task (IDs 5--34). Totals are out of 300 per suite. Bold marks the highest positive count within each task and suite.}
\label{tab:supp_selection_libero}
\setlength{\tabcolsep}{4pt}
\begin{tabular*}{\linewidth}{@{\extracolsep{\fill}}lrrrrr@{\qquad}rrrrr@{}}
\toprule
 & \multicolumn{5}{c}{Spatial} & \multicolumn{5}{c}{Object} \\
\cmidrule(lr){2-6}\cmidrule(l){7-11}
ID & Base & Random & TOPReward & Robometer & PIVOT & Base & Random & TOPReward & Robometer & PIVOT \\
\midrule
00 & 29 & \textbf{30} & 29 & \textbf{30} & \textbf{30} & 18 & 21 & 21 & 18 & \textbf{26} \\
01 & 26 & 26 & 26 & 26 & \textbf{27} & \textbf{30} & \textbf{30} & \textbf{30} & \textbf{30} & \textbf{30} \\
02 & 28 & 29 & 28 & 29 & \textbf{30} & \textbf{30} & \textbf{30} & \textbf{30} & \textbf{30} & \textbf{30} \\
03 & 21 & \textbf{24} & 22 & 23 & \textbf{24} & \textbf{30} & \textbf{30} & \textbf{30} & \textbf{30} & \textbf{30} \\
04 & 25 & 26 & 26 & \textbf{27} & 26 & \textbf{30} & \textbf{30} & \textbf{30} & \textbf{30} & \textbf{30} \\
05 & 28 & 27 & 27 & 24 & \textbf{29} & \textbf{29} & 27 & 27 & \textbf{29} & \textbf{29} \\
06 & 19 & 20 & 20 & 20 & \textbf{22} & 28 & \textbf{30} & 28 & 29 & \textbf{30} \\
07 & \textbf{30} & \textbf{30} & 29 & \textbf{30} & 29 & 12 & 9 & 11 & 17 & \textbf{18} \\
08 & 22 & 21 & \textbf{25} & \textbf{25} & 21 & \textbf{30} & \textbf{30} & \textbf{30} & \textbf{30} & \textbf{30} \\
09 & 3 & 2 & \textbf{4} & 2 & \textbf{4} & \textbf{30} & \textbf{30} & \textbf{30} & \textbf{30} & \textbf{30} \\
\addlinespace[2pt]
Total & 231 & 235 & 236 & 236 & \textbf{242} & 267 & 267 & 267 & 273 & \textbf{283} \\
\midrule
 & \multicolumn{5}{c}{Goal} & \multicolumn{5}{c}{Long} \\
\cmidrule(lr){2-6}\cmidrule(l){7-11}
ID & Base & Random & TOPReward & Robometer & PIVOT & Base & Random & TOPReward & Robometer & PIVOT \\
\midrule
00 & 23 & 25 & \textbf{28} & 26 & 24 & 6 & 6 & 2 & 5 & \textbf{8} \\
01 & \textbf{30} & 29 & \textbf{30} & \textbf{30} & \textbf{30} & 15 & \textbf{18} & 12 & \textbf{18} & 17 \\
02 & 29 & 29 & \textbf{30} & \textbf{30} & \textbf{30} & \textbf{19} & 14 & 16 & 16 & 17 \\
03 & 10 & 11 & 9 & 8 & \textbf{12} & \textbf{29} & 26 & 27 & \textbf{29} & 28 \\
04 & 25 & \textbf{27} & 22 & 25 & 20 & 3 & 5 & 5 & 3 & \textbf{9} \\
05 & 26 & 26 & 25 & 27 & \textbf{29} & 0 & 0 & 0 & 0 & 0 \\
06 & \textbf{30} & \textbf{30} & \textbf{30} & \textbf{30} & 29 & 10 & 8 & 5 & 10 & \textbf{12} \\
07 & \textbf{30} & \textbf{30} & \textbf{30} & \textbf{30} & \textbf{30} & 9 & 8 & 6 & \textbf{12} & 10 \\
08 & \textbf{30} & \textbf{30} & \textbf{30} & \textbf{30} & \textbf{30} & 0 & 0 & 0 & 0 & 0 \\
09 & 29 & 29 & 28 & \textbf{30} & \textbf{30} & \textbf{3} & \textbf{3} & 1 & 0 & 2 \\
\addlinespace[2pt]
Total & 262 & \textbf{266} & 262 & \textbf{266} & 264 & 94 & 88 & 74 & 93 & \textbf{103} \\
\bottomrule
\end{tabular*}
\end{table}

\section{Offline Reward-Weighted Behavior Cloning}
\label{sec:supp_cloning}

\subsection{From progress to imitation weights}
Aligning a mug can enable a grasp several controls before the progress
score rises. A segment can also score highly because it starts near the
goal. We weight imitation by local gains and by advances observed soon
afterward, building on weighted regression~\citep{peng2019awr} and
GVL's use of progress increments as weights~\citep{ma2025gvl}. A single
reference defines the progress coordinate and the stages used to score
these later advances.

For ten-control action chunk $i$ in rollout $e$, we combine a local weight
$L_{ei}$ with an allocation $A_{ei}$ derived from later stage advances:
\begin{equation}
w_{ei}=(1-\rho)L_{ei}+\rho\left[\epsilon_w+
  (\bar L_e-\epsilon_w)\frac{A_{ei}}{\bar A_e}\right],
\label{eq:supp_bc_weight}
\end{equation}
where bars denote means over chunks in $e$. If the rollout has no
stage credit, we use $w_{ei}=L_{ei}$. The future term redistributes
the weight above the floor $\epsilon_w$ while preserving the rollout's
mean. Later stage advances change which actions receive credit within
a rollout. Local weights set how much the rollout contributes overall.

\paragraph{Local weight $L_{ei}$.}
We sample $G_R$ every $d_{\rm BC}$ controls and affinely rescale it to
the reference-normalized progress $p$, mapping the reference start and
end to zero and one without clipping. To reward consistent
progress over a weighting block $b$ of duration $h_b$, we compute
\begin{equation}
r_b=\frac{d_{\rm BC}}{h_b}\frac{[\Delta p_b]_+^2}
{\max(\mathrm{TV}_b,\epsilon_v)}.
\label{eq:supp_bc_local_gain}
\end{equation}
Here $\mathrm{TV}_b$ sums absolute changes in the block. For a given
net gain, reversals increase the denominator and reduce credit. The
trajectory-level progress gain $Q_e$ is the peak of a trailing-median progress trace
above its starting value, so a single high frame has less influence.
Within task $k$, let $R_k$ be the control-weighted midrank on $[0,1]$.
For a chunk in block $b$, the local weight in
Eq.~\eqref{eq:supp_bc_weight} is
\begin{equation}
\begin{aligned}
v_b &= \exp\!\big(\beta_r[R_k(r_b)-1]+\beta_q[R_k(Q_e)-1]\big),\\
L_{ei} &= \epsilon_w+(1-\epsilon_w)\frac{v_b}{\mathbb E_k[v]}.
\end{aligned}
\label{eq:supp_bc_local_weight}
\end{equation}
The expectation weights blocks by duration. Ranks compare local
gains and trajectory-level progress gains within each task.

\paragraph{Future-stage allocation $A_{ei}$.}
To assign credit to actions before a visible advance, place $J$ stages
at equally spaced index fractions of the usable reference nodes. The
stage at fraction $j/J$ takes the $m_+$ nodes before its exclusive end
index $\max\{m_++1,\lfloor j n_R^*/J\rfloor\}$ and up to $m_-$ immediately
preceding nodes as background. Here $n_R^*$ is the usable node count.
The stage-specific matching contrast is the log ratio of mean kernel
matches to the stage and background. Its mean on stage nodes maps to
one and its mean on background nodes to zero. We smooth this contrast
with a trailing median. Let $U_j(t)$ denote the resulting score for stage $j$ and let $t_h$ be
the future time at offset $h$, clipped at the last observation.
Writing $\Delta_h U_j=U_j(t_h)-U_j(t)$, the credit is
\begin{equation}
c_j(t)=\max_{h\in\mathcal H}
\begin{cases}
\Delta_h U_j\,\sigma(\gamma[U_j(t_h)-\tau]),&
\substack{U_j(t_h)\geq\tau,\\\Delta_h U_j\geq\delta},\\
0,&\text{otherwise}.
\end{cases}
\label{eq:supp_bc_credit}
\end{equation}
Here $\sigma$ is the sigmoid. Let $C_{eij}$ be the average credit over
the decision boundaries in chunk $i$, and $\mathcal J_e$ the stages whose
total credit exceeds $\epsilon_a$. The allocation in
Eq.~\eqref{eq:supp_bc_weight} is
\begin{equation}
A_{ei}=\frac{1}{|\mathcal J_e|}
\sum_{j\in\mathcal J_e}\frac{C_{eij}}{\sum_{i'} C_{ei'j}}.
\label{eq:supp_bc_future_allocation}
\end{equation}

Each weight is positive, has no upper cap, and applies to all controls
in its chunk. The mean weight is one per task under the training
sampler. We compute weights before training and multiply the per-chunk
flow-matching loss in main Eq.~(11) by $w_{ei}$. The loss averages over
controls and action dimensions. In discounted RL, potential-based
shaping would add a discount-adjusted score difference to the task
reward and use a consistent terminal convention~\citep{ng1999shaping}.

\paragraph{Weighting baselines.}
Uniform BC sets all weights to one. TOPReward uses its published
capped exponential $\min\{\exp(\beta_{\rm T}\,\Delta S_b),c_{\rm T}\}$
and published coefficients~\citep{chen2026topreward}. Here $\Delta S_b$
is the change in raw affirmative-token log-probability across the
same weighting block, without score or weight normalization. Each score
uses the front-camera prefix, uniformly subsampled to at most $m_{\rm T}$
frames with their timestamps. We duplicate the first frame for the
single-frame prefix and use the native prompt. The comparison evaluates
each estimator together with its weighting rule. Table~\ref{tab:supp_bc_weights}
lists the weighting parameters.

\begin{table}[tb]
\centering
\begin{minipage}[t]{0.485\linewidth}
\vspace{0pt}
\centering\footnotesize
\captionsetup{font=footnotesize,skip=4pt}
\caption{\textbf{Progress weighting parameters.} Steps and offsets are in controls unless stated otherwise.}
\label{tab:supp_bc_weights}
\renewcommand{\arraystretch}{1.12}
\setlength{\tabcolsep}{3.5pt}
\begin{tabularx}{\linewidth}{>{\raggedright\arraybackslash}Xr}
\toprule
Setting & Value \\
\midrule
Score stride $d_{\rm BC}$, block, chunk & 5, 30, 10 \\
Local variation floor $\epsilon_v$ & $10^{-12}$ \\
Rank gains $(\beta_r,\beta_q)$ & $(8,2)$ \\
Median widths (rollout / stage) & 7 / 3 obs. \\
Stages and nodes $(J,m_+,m_-)$ & $(4,3,6)$ \\
Future offsets $\mathcal H$ & $\{10,20,25\}$ \\
Stage gates and gain $(\tau,\delta,\gamma)$ & $(0.5,0.02,8)$ \\
Activity threshold $\epsilon_a$ & $10^{-6}$ \\
Future share $\rho$ and floor $\epsilon_w$ & 0.5, 0.05 \\
TOPReward $(\beta_{\rm T},c_{\rm T},m_{\rm T})$ & $(0.2,2,15)$ \\
\bottomrule
\end{tabularx}
\end{minipage}\hfill
\begin{minipage}[t]{0.485\linewidth}
\vspace{0pt}
\centering\footnotesize
\captionsetup{font=footnotesize,skip=4pt}
\caption{\textbf{Data and training configuration for behavior cloning.} Shared across all BC weighting variants.}
\label{tab:supp_bc_config}
\renewcommand{\arraystretch}{1.12}
\setlength{\tabcolsep}{3.5pt}
\begin{tabularx}{\linewidth}{>{\raggedright\arraybackslash}Xr}
\toprule
Setting & Value \\
\midrule
Rollout length, collector noise & 500, $(1,2)$ \\
Reference ends (tasks 0, 9) & 265, 230 \\
Expert demo IDs (2, 4, 5, 6) & 0, 0, 24, 0 \\
AdamW updates and warmup & 1,200, 100 \\
Cosine LR (peak, final) & $10^{-4},10^{-5}$ \\
Batch and microbatch & 64, 16 \\
LoRA rank and $\alpha$ & 16, 32 \\
Weight decay, gradient clip & 0.01, 1 \\
Flow time $(a,b,\nu)$: $au{+}b$, $\mathrm{Beta}(\nu,1)$ & $0.999,0.001,1.5$ \\
Training seeds & 7, 2026, 2027 \\
\bottomrule
\end{tabularx}
\end{minipage}
\end{table}

\subsection{Training and evaluation}
We use 180 rollouts on LIBERO Long tasks 0, 2, 4, 5, 6, and 9. For each
task we collect 15 ever-successful executions from the official
full-data $\pi_{0.5}$ policy and 15 never-successful executions from
an earlier RLinf LoRA policy, distinct from the student. Both
collections use action-sampling noise and record the full horizon,
including controls after the first success. Training and reference
starts differ from the official evaluation starts. The recordings
yield 9,000 nonoverlapping chunks. Task 0 and 9 references are successful
training prefixes at the endpoints in Table~\ref{tab:supp_bc_config}.
The other tasks use official expert demonstrations, omitting the
replay-derived final node only when constructing the future stages.

All students initialize from the released RLinf few-shot SFT checkpoint
and update LoRA adapters in the text backbone and action expert.
We draw tasks uniformly, then draw a rollout by valid control count
and a chunk by valid length. All methods use the native flow-matching
target, Gaussian noise minus the normalized action chunk, and the same
time sampler.

\paragraph{Evaluation.}
We evaluate the final checkpoints directly from the same 50 official
initializations per task with environment seed 7. At each decision, the
policy generates an action chunk from unit-scale noise using ten flow
steps and executes its first five controls. Episodes are limited to
520 controls.
\begin{table}[t]
\centering\small
\caption{\textbf{BC success by training seed.} Columns give LIBERO Long task IDs. Each task has 50 initializations. Bold marks the highest count for each task and overall within each training seed, including ties.}
\label{tab:supp_bc_runs}
\setlength{\tabcolsep}{3pt}
\begin{tabular*}{\linewidth}{@{\extracolsep{\fill}}llrrrrrrr@{}}
\toprule
Seed & Weighting & 0 & 2 & 4 & 5 & 6 & 9 & Total \\
\midrule
7 & Uniform & 8 & 14 & \textbf{16} & 20 & \textbf{18} & 8 & 84 \\
 & TOPReward & 6 & 8 & \textbf{16} & 17 & 16 & 7 & 70 \\
 & PIVOT & \textbf{12} & \textbf{27} & \textbf{16} & \textbf{45} & 17 & \textbf{19} & \textbf{136} \\
\addlinespace[2pt]
2026 & Uniform & 11 & 8 & 13 & 11 & 8 & 11 & 62 \\
 & TOPReward & 10 & 17 & 16 & 13 & 12 & 10 & 78 \\
 & PIVOT & \textbf{20} & \textbf{24} & \textbf{18} & \textbf{43} & \textbf{21} & \textbf{22} & \textbf{148} \\
\addlinespace[2pt]
2027 & Uniform & 9 & 13 & \textbf{23} & 14 & 9 & \textbf{7} & 75 \\
 & TOPReward & 1 & 12 & 19 & 20 & \textbf{11} & 4 & 67 \\
 & PIVOT & \textbf{27} & \textbf{17} & 13 & \textbf{36} & 4 & \textbf{7} & \textbf{104} \\
\bottomrule
\end{tabular*}
\end{table}

PIVOT has the highest total in all three training runs
(Table~\ref{tab:supp_bc_runs}). Uniform BC has the highest across-seed
mean on the two-mug task (main Table~5).

\begin{figure}[!b]
\centering
\includegraphics[width=0.90\textwidth]{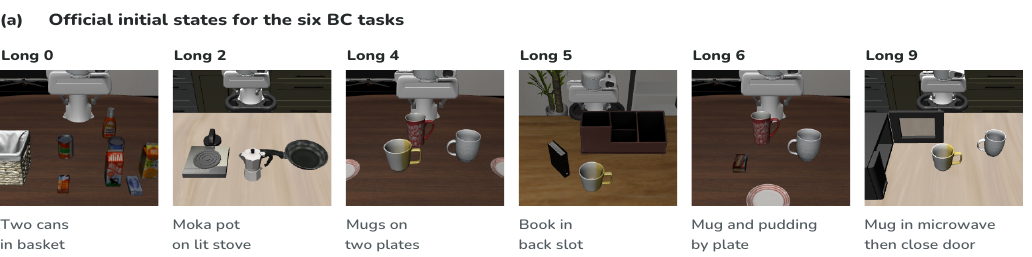}\par
\smallskip
\includegraphics[width=0.90\textwidth]{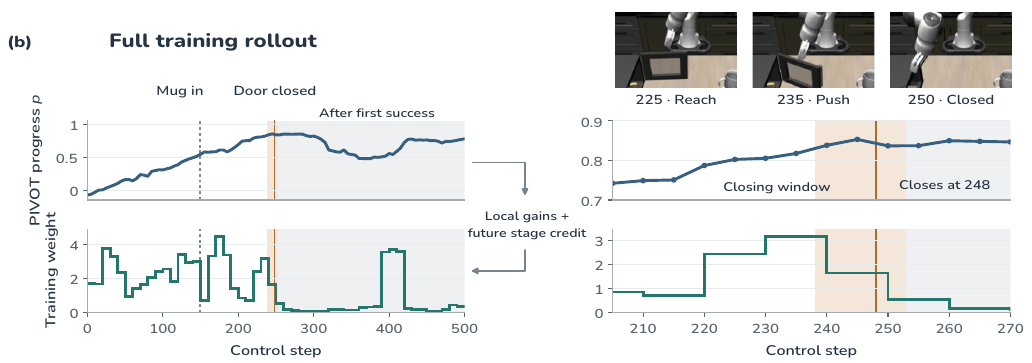}\par
\smallskip
\includegraphics[width=0.90\textwidth]{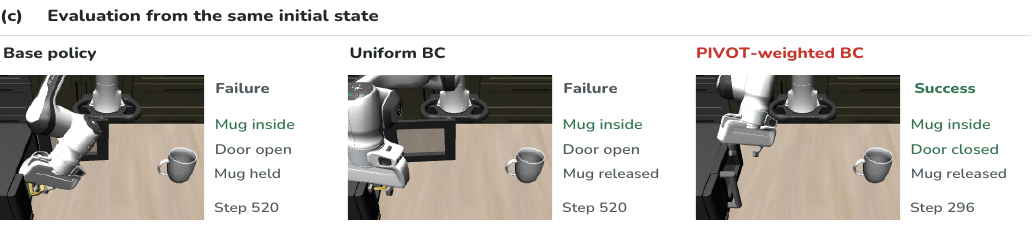}
\caption{\textbf{Training weight and policy execution around microwave
closure.}
(a) The same official initialization index is shown for each of the
six LIBERO Long tasks. (b) The reference-normalized progress trace $p$ and the per-chunk imitation weights
come from a successful training rollout. The close-up shows actions
leading to door closure, with the corresponding frames above.
(c) Three policies execute directly from a separate official
initialization. The BC checkpoints use training seed 2026.}
\label{fig:supp_bc_closing}
\end{figure}

\subsection{Assigning weight to the closing action}
\label{sec:supp_bc_closing}

Closing the microwave door completes a separate step after the mug is
inside. Figure~\ref{fig:supp_bc_closing} shows the six training tasks
and traces the weights around this step in a successful recorded
rollout. The policy places the mug inside and later closes the door at
step 248. The future-stage term allocates weight to controls that move
the door toward closure. In the highlighted window, the average weight
is 1.61 with the full rule and 0.29 with the local term alone.

From the same held-out initialization, the base policy and Uniform BC
both move the mug into the microwave and leave the door open at the
episode limit. The base policy is still holding the mug, and Uniform
BC has released it. PIVOT-weighted BC places the mug and closes the door
at step 296.

\subsection{Applying local and future-gain weighting to TOPReward}
\label{sec:supp_bc_weighting_comparison}

To assess how the weighting rule contributes to PIVOT's gain over
TOPReward, we retrain TOPReward-weighted BC at seed 2026. We use the same local
weighting and allocate future credit from the largest positive increase
in TOPReward's own smoothed scores over the 10-, 20-, and 25-control
horizons, rather than from reference-stage matches.
This increases TOPReward's overall success by 11.3 percentage points.
PIVOT retains a 12.0-point advantage over this weighting at the same seed
(Table~\ref{tab:supp_bc_weighting_comparison}).

\begin{table}[!h]
\vspace{-4pt}
\centering\small
\captionsetup{skip=4pt}
\caption{\textbf{BC success with different weighting rules.} Success rates
(\%) at training seed 2026 on the same 50 official initializations
per LIBERO Long task. The first and last rows denote TOPReward-weighted BC and PIVOT-weighted BC
from main Table~5.}
\label{tab:supp_bc_weighting_comparison}
\renewcommand{\arraystretch}{0.96}
\setlength{\tabcolsep}{2pt}
\begin{tabular*}{\linewidth}{@{\extracolsep{\fill}}lrrrrrrr@{}}
\toprule
Method & 0 & 2 & 4 & 5 & 6 & 9 & Overall \\
\midrule
TOPReward & 20 & 34 & 32 & 26 & 24 & 20 & 26.0 \\
TOPReward + local/future & 22 & \textbf{64} & 28 & 44 & \textbf{54} & 12 & 37.3 \\
PIVOT & \textbf{40} & 48 & \textbf{36} & \textbf{86} & 42 & \textbf{44} & \textbf{49.3} \\
\bottomrule
\end{tabular*}
\vspace{-6pt}
\end{table}

\section{Reference Robustness and Failure Boundaries}
\label{sec:supp_reference_robustness}

Main Fig.~6 examines reference substitutions within an OXE group and
across tasks. Here we keep each task and its queries the same and
vary the reference appearance, source dataset, or demonstrated
execution order (Table~\ref{tab:supp_reference_robustness}).

\begin{wraptable}[9]{r}{0.53\textwidth}
\vspace{-10pt}
\centering\footnotesize
\captionsetup{font=footnotesize,skip=3pt}
\caption{\textbf{Temporal ordering under reference changes.}
$\operatorname{VOC}_0$ averaged over queries and independently fitted references.}
\label{tab:supp_reference_robustness}
\renewcommand{\arraystretch}{1.08}
\setlength{\tabcolsep}{3.5pt}
\begin{tabularx}{\linewidth}{l>{\raggedright\arraybackslash}Xrr}
\toprule
 & & \multicolumn{2}{c}{$\operatorname{VOC}_0$} \\
\cmidrule(lr){3-4}
Queries & Reference change & Orig. & Changed \\
\midrule
LIBERO (8) & Appearance, same order & 0.9998 & 0.9997 \\
OXE (16) & Dataset, same steps & 0.890 & 0.796 \\
LIBERO (8) & Order, same scene & 0.9998 & $-0.4552$ \\
\bottomrule
\end{tabularx}
\vspace{-6pt}
\end{wraptable}

\paragraph{Appearance and order in LIBERO.}
We score eight soup-first queries for the two-can placement task.
From eight separate initial states, the same scripted controller
generates successful references for both valid placement orders.
We change appearance in the soup-first reference renderings by
rotating the front viewpoint by $25^\circ$ and altering lighting and
materials, keeping the physical execution unchanged. Scoring uses
both views, full-data LIBERO-SFT $\pi_{0.5}$ layer 15, and reference
frames every five controls through the second stable placement.

For each simulator-labeled placement, we compare two observations
before it against two after it, giving ties half credit.
Changing appearance lowers local accuracy from 97.5\% to 96.3\%.
Reversing the reference's placement order lowers it to 44.1\%
and makes temporal correlation negative. The first placement is
most affected (95.3\% to 12.5\%): both executions have one object
in the basket, but its identity differs.

\paragraph{A shared subtask across two datasets.}
We crop Stanford Hydra and VIOLA recordings in OXE~\citep{oxe2023}
to picking up a coffee pod, inserting it, and closing the lid.
Each dataset supplies eight queries and two references, with the
same instruction, two camera views, and base $\pi_{0.5}$ layer-13
features. We sample 24 reference frames and score queries at 2\,Hz.
For each query, we score with each reference separately and average
the correlations within each reference source. Cross-dataset
references retain a VOC$_0$ of 0.796.

\begin{figure}[p]
\centering
\includegraphics[width=.96\textwidth]{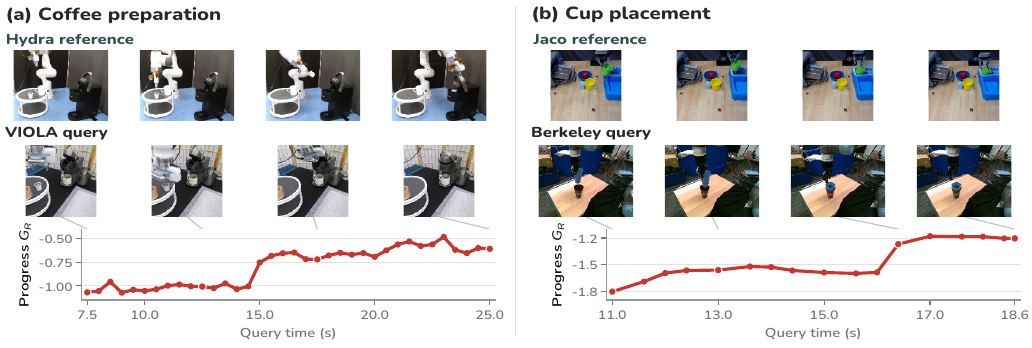}
\caption{\textbf{Cross-domain progress examples.}
Reference matches (top), query frames (middle), and raw PIVOT progress (bottom).}
\label{fig:supp_cross_domain_cases}
\end{figure}

Figure~\ref{fig:supp_cross_domain_cases} shows qualitative examples of
cross-domain progress estimation.

\section{Progress through Partial Completion}
\label{sec:supp_bc_progress_gallery}
\begin{figure}[p]
\centering
\includegraphics[width=.98\textwidth,height=.64\textheight,keepaspectratio]{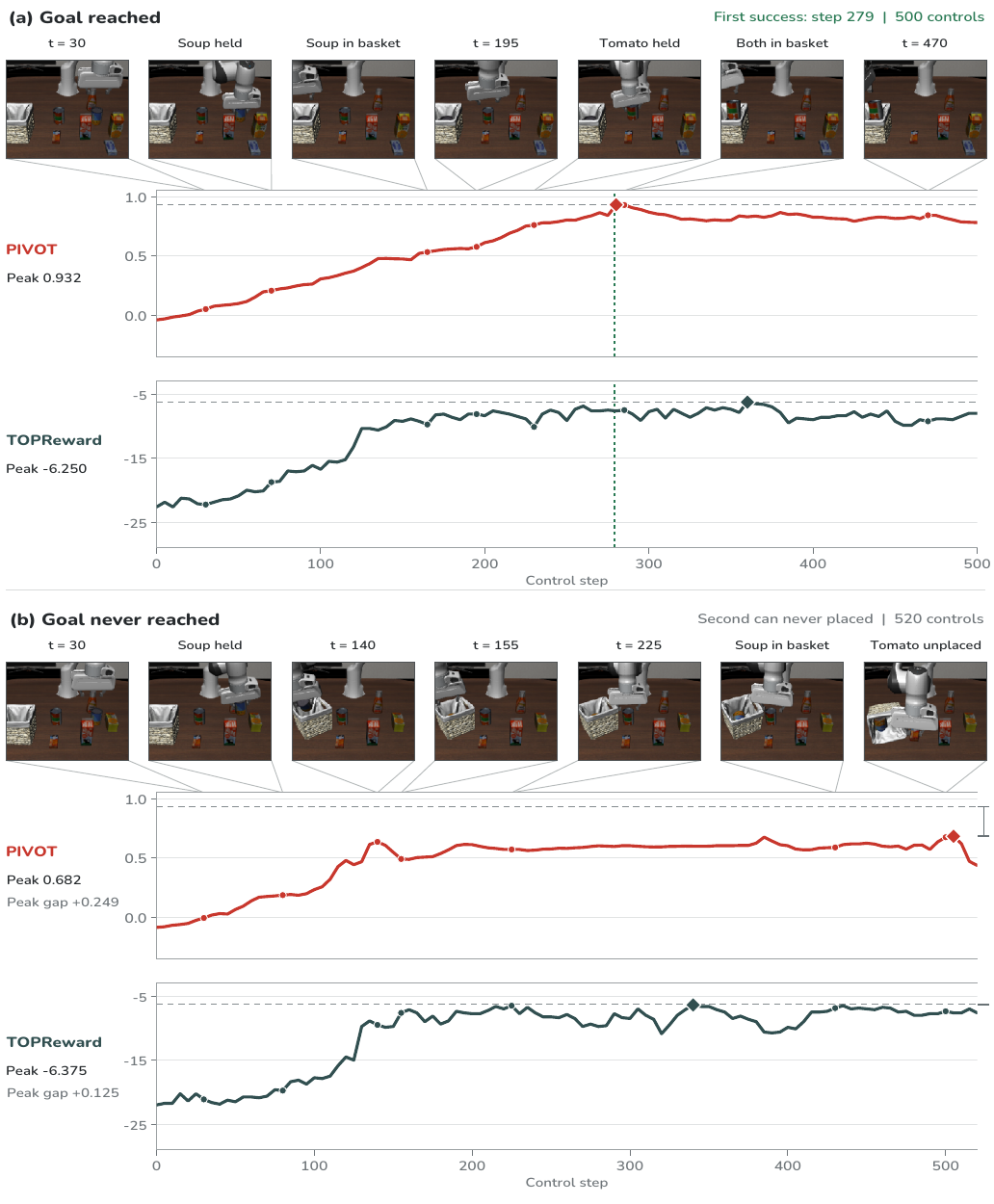}
\caption{\textbf{Place both cans in the basket.} The incomplete rollout eventually places the soup can but never places the tomato sauce.}
\label{fig:supp_bc_trace00}
\end{figure}

\begin{figure}[p]
\centering
\includegraphics[width=.98\textwidth,height=.84\textheight,keepaspectratio]{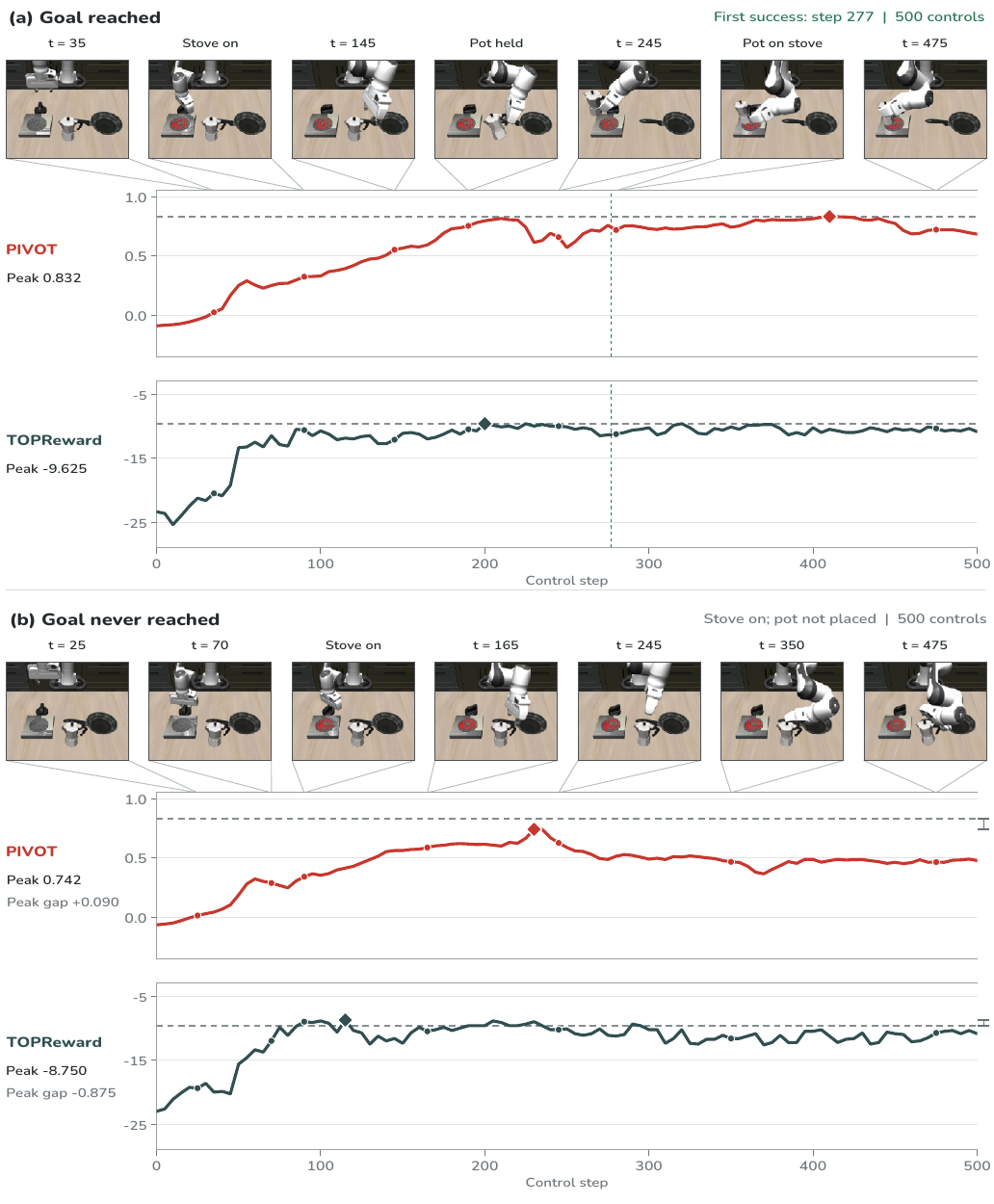}
\caption{\textbf{Turn on the stove and place the moka pot on it.} The incomplete rollout turns the stove on but does not grasp or place the moka pot.}
\label{fig:supp_bc_trace02}
\end{figure}

\begin{figure}[p]
\centering
\includegraphics[width=.98\textwidth,height=.84\textheight,keepaspectratio]{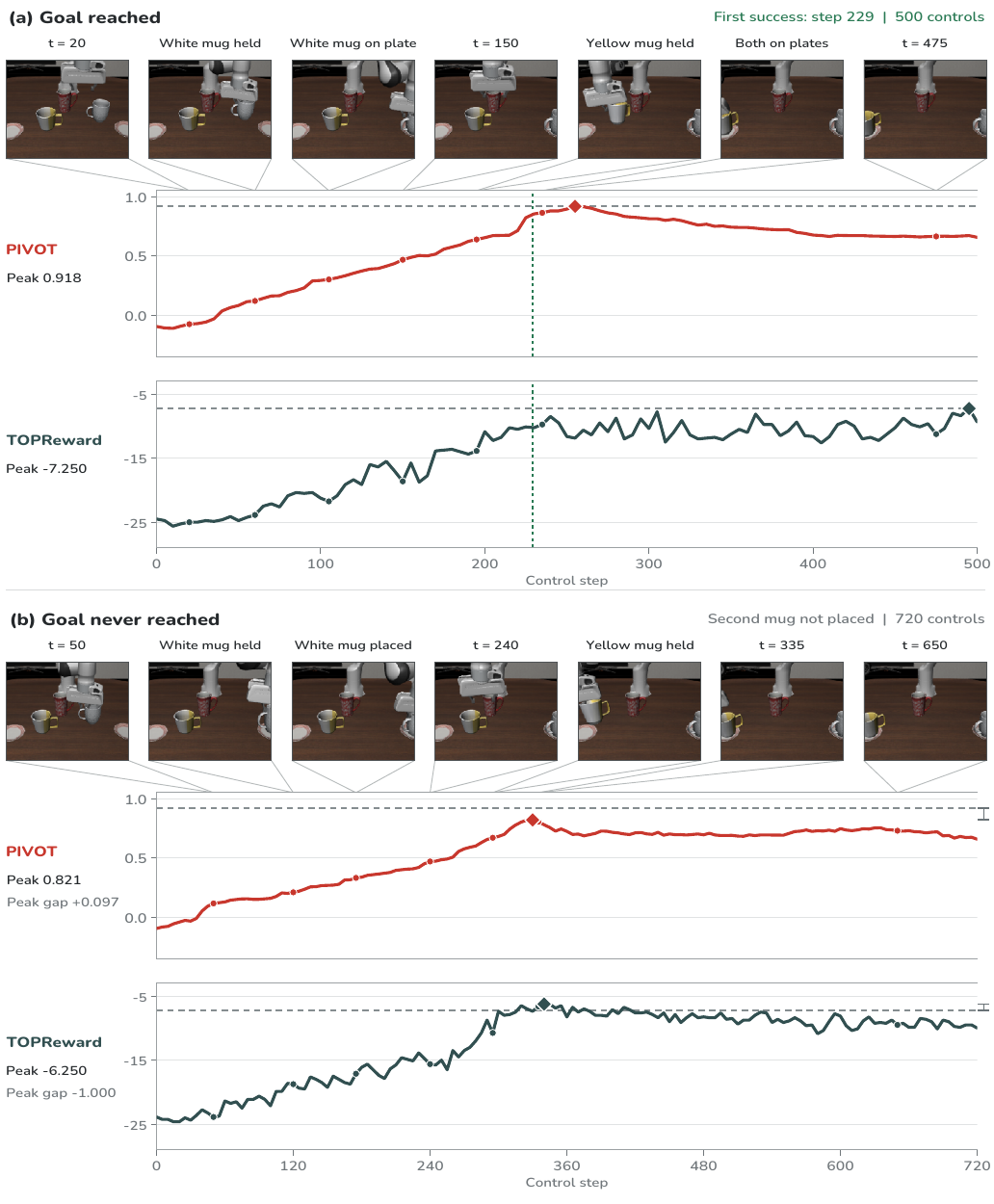}
\caption{\textbf{Place the two mugs on their respective plates.} The incomplete rollout places the first mug and grasps the second, but does not achieve the second placement.}
\label{fig:supp_bc_trace04}
\end{figure}

\begin{figure}[p]
\centering
\includegraphics[width=.98\textwidth,height=.84\textheight,keepaspectratio]{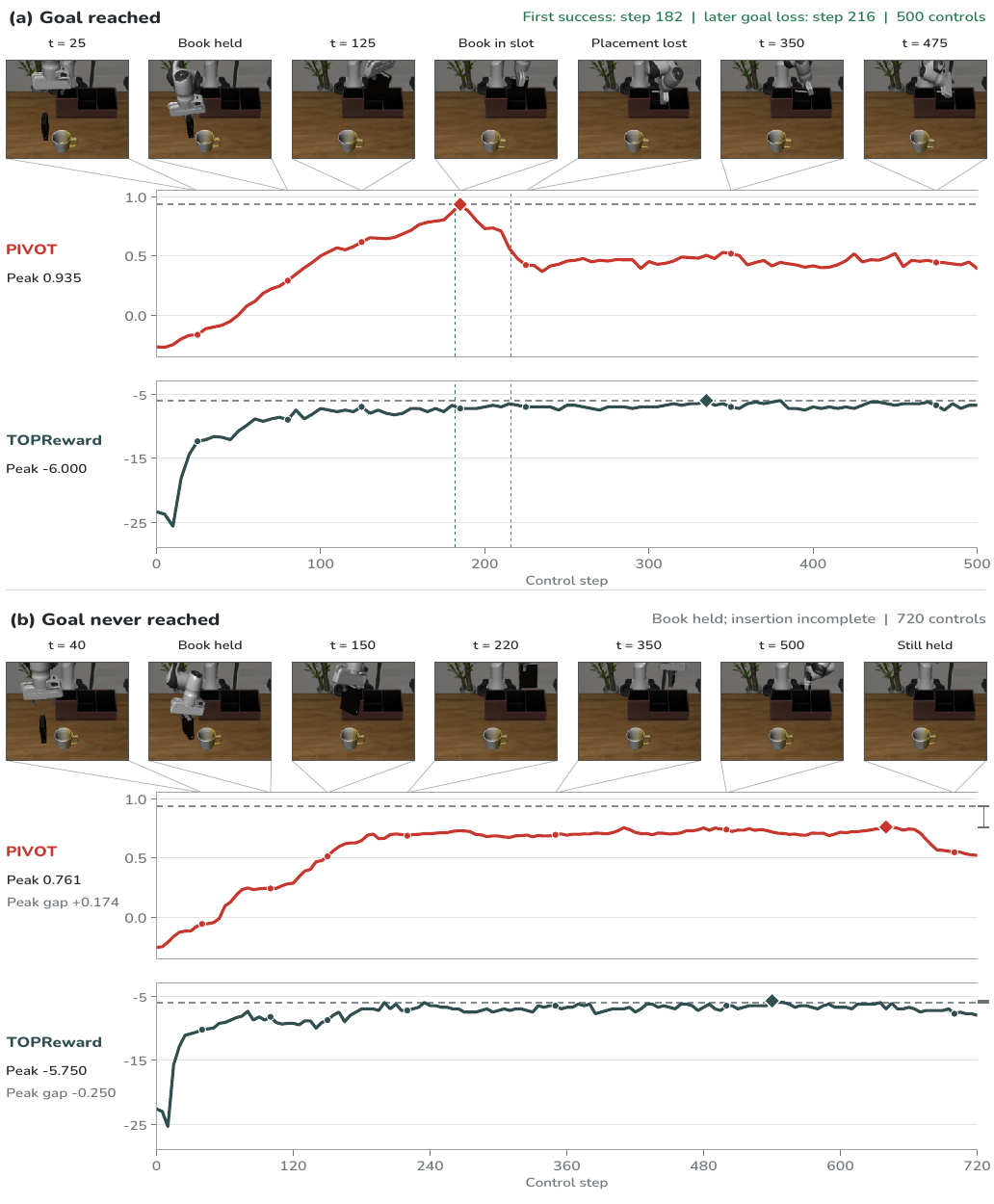}
\caption{\textbf{Place the book in the back compartment of the caddy.} The incomplete rollout holds the book but never completes insertion; the goal-reaching execution later loses its achieved placement.}
\label{fig:supp_bc_trace05}
\end{figure}

\begin{figure}[p]
\centering
\includegraphics[width=.98\textwidth,height=.84\textheight,keepaspectratio]{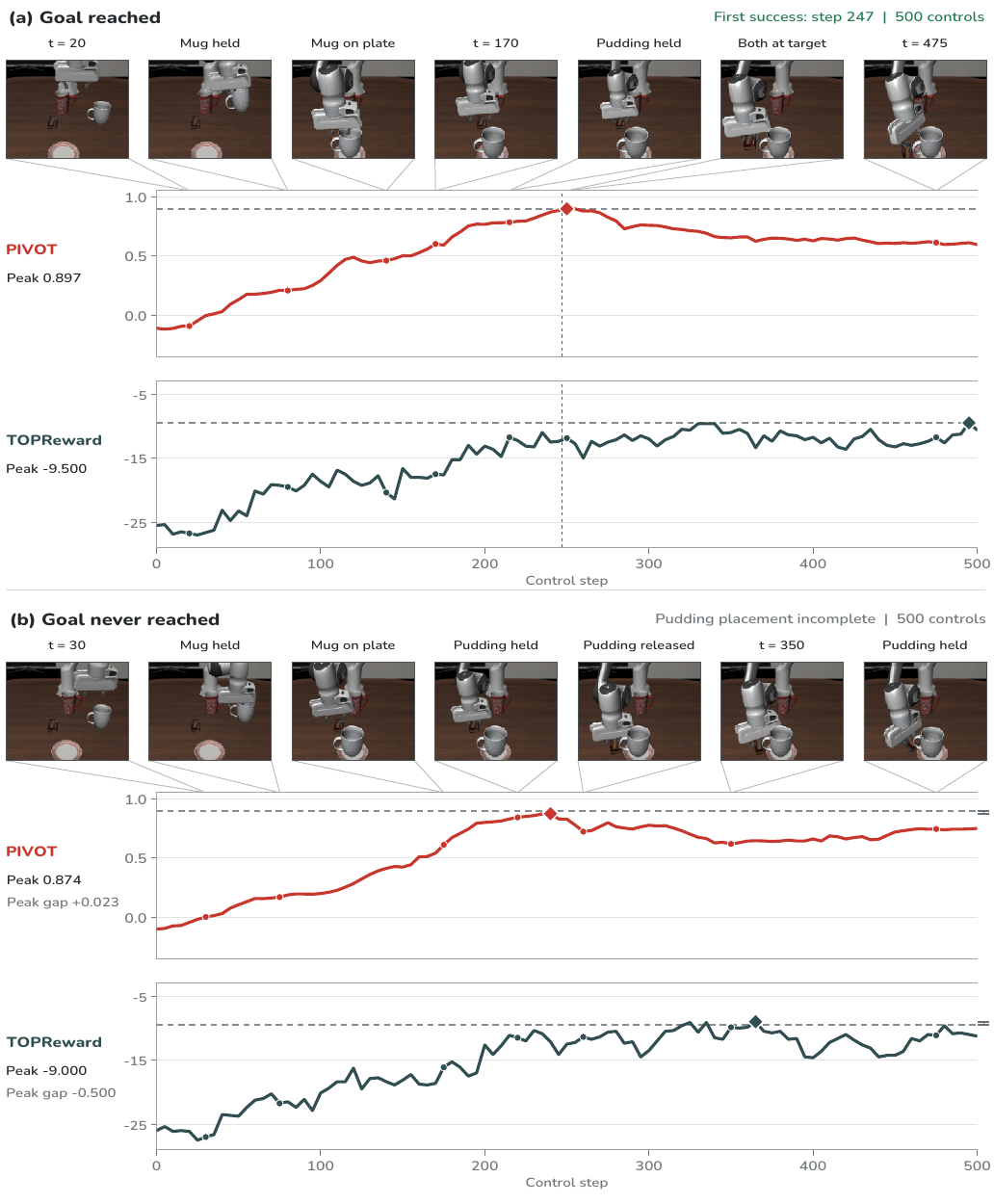}
\caption{\textbf{Place the mug on the plate and the pudding to its right.} The incomplete rollout places the mug but fails to place the pudding at its target.}
\label{fig:supp_bc_trace06}
\end{figure}

\begin{figure}[p]
\centering
\includegraphics[width=.98\textwidth,height=.84\textheight,keepaspectratio]{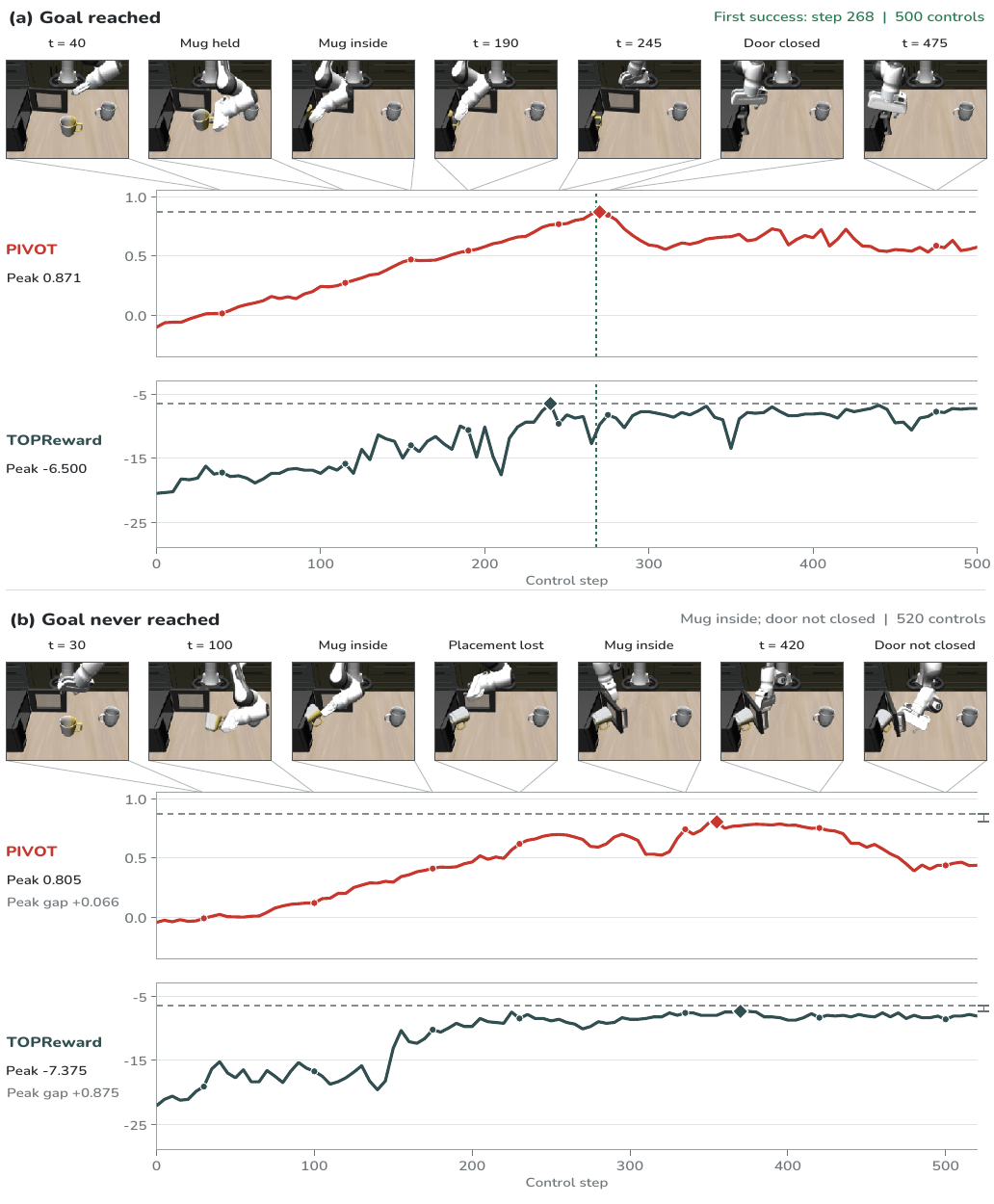}
\caption{\textbf{Place the mug in the microwave and close the door.} The incomplete rollout reaches the insertion subgoal but never closes the door.}
\label{fig:supp_bc_trace09}
\end{figure}

Figures~\ref{fig:supp_bc_trace00}--\ref{fig:supp_bc_trace09} illustrate
partial completion across the six BC tasks. Each selected pair contrasts
a training rollout reaching the full goal at least once
(Sec.~\ref{sec:supp_cloning}) with an additional rollout making progress
but never reaching the full goal. We use the same estimators and references
as in BC. Seven front-view frames connect to their control steps. Curves
show PIVOT's reference-normalized progress $p$ and TOPReward's raw
affirmative-token log-probability on shared scales within each estimator.
Diamonds mark peaks; horizontal dashed lines show the goal-reaching
peak. Peak gap subtracts the incomplete rollout's peak from this peak
before rounding. Green dashed lines mark first success, and the gray
dashed line in Fig.~\ref{fig:supp_bc_trace05} marks subsequent goal loss.

\paragraph{Progress and setbacks.}
PIVOT recognizes the progress made by incomplete executions, yet
the trajectory that attains the task goal reaches a higher peak in
each illustrated pair. By contrast, TOPReward can assign a higher
peak to an execution even when an essential step remains unfinished.
Figure~\ref{fig:supp_bc_trace05} also illustrates how progress can
be lost after an initial success. PIVOT's score rises as the robot
places the book in the caddy, then falls when the placement is lost,
whereas TOPReward remains high. Such changes in the score provide
feedback not only on how far the robot has progressed, but also
on whether its subsequent actions preserve that progress.

\FloatBarrier
\end{document}